\documentclass[10pt,a4paper]{article}

\usepackage[margin=2.2cm]{geometry}
\usepackage{lmodern}
\usepackage{graphicx}
\usepackage{cite}
\usepackage{amsmath,amssymb,amsfonts}
\usepackage{booktabs}
\usepackage{array}
\usepackage{url}

\usepackage{caption}
\usepackage{tikz}
\usetikzlibrary{arrows.meta, positioning}
\usepackage[hidelinks]{hyperref}

\title{Before, After, and Four Years On: How ChatGPT Changed Global and Sri Lankan IT Careers (2022--2026)}

\author{Saadh Jawwadh\thanks{Corresponding author: \texttt{saadh.j@iit.ac.lk}} \\
\textit{Informatics Institute of Technology} \\
Colombo, Sri Lanka \\
\texttt{saadh.j@iit.ac.lk}}

\date{}

\begin{document}

\maketitle

\begin{abstract}
Four years after ChatGPT launched in November 2022, debate over IT careers still swings between mass job-loss warnings and claims of effortless speedups. This review synthesizes 51 academic, administrative, repository, macro-layoff, and frontier-lab sources (2022--2026), anchored by 77 quote-verified records from 10 open-access papers. Controlled trials report 21\%--55.8\% faster coding (+26.08\% corporate tasks), yet gains fade in mature settings: meta-analytic estimates fall from $g{=}0.73$ in labs to $g{=}0.19$ in enterprise and $g{=}0.01$ in open-source code, experienced maintainers ran 19\% slower, Cursor raised composite static-analysis warnings by 30.26\% and cognitive complexity by 41.64\%, and DORA 2025 links 90\% daily AI use to lower delivery stability. On layoffs, the 2022--2023 peak (265,660 cuts) began before ChatGPT from pandemic overhiring and rate hikes, before shifting to ``AI-washing'' and 14\%--20\% U.S. entry-level contraction. Sri Lanka combines South Asia's highest AI posting share (7.3\%) with its lowest complementarity and 2022 migration losses, despite \$1.5B--\$1.64B IT/ITES exports. We close with Forward Deployed Engineering, an AI-off undergraduate roadmap, and five engineer pivot tracks.
\end{abstract}


\begin{figure}[t]
\centering
\resizebox{\textwidth}{!}{%
\begin{tikzpicture}[
    node distance=0.45cm and 0.45cm,
    box/.style={
        draw=black!75,
        rounded corners=3pt,
        fill=blue!4,
        text width=3.85cm,
        minimum height=1.4cm,
        align=center,
        font=\footnotesize
    },
    secbox/.style={
        draw=red!65!black,
        rounded corners=3pt,
        fill=red!4,
        text width=3.85cm,
        minimum height=1.4cm,
        align=center,
        font=\footnotesize
    },
    arr/.style={-{Stealth[length=2mm]}, thick, draw=black!70}
]
\node[box] (n1) {\textbf{1. Before Nov 2022}\\Volume-driven ladder;\\ZIRP boom \& early 2022 dip};
\node[box, right=of n1] (n2) {\textbf{2. Late 2022: Launch}\\ChatGPT hits $\sim$10\% of adults;\\2022--23 layoffs peak at 266k};
\node[box, right=of n2] (n3) {\textbf{3. 2023--24: Copilot Boom}\\+55.8\% JS RCT; +26.1\% corp;\\57\% augment, 43\% automate};
\node[box, right=of n3] (n4) {\textbf{4. Early Hiring Cracks}\\$-$21\% freelance coding;\\senior-biased hiring begins};

\node[secbox, below=0.68cm of n1] (n5) {\textbf{5. 2025--26: Debt \& Agents}\\+19\% METR slow; +41.6\% comp.;\\90\% DORA use, lower stability};
\node[secbox, right=of n5] (n6) {\textbf{6. Layoffs vs. AI Reality}\\AI-washing (55k cuts) +\\$-$14--20\% US entry roles};
\node[secbox, right=of n6] (n7) {\textbf{7. Sri Lanka Dual Shock}\\7.3\% AI ads, lowest compl.\\+ 2022 migration shock};
\node[secbox, right=of n7] (n8) {\textbf{8. 2026 Paths \& Pivots}\\FDE, Applied AI, Cloud/SRE,\\AI-off core for grads};

\draw[arr] (n1) -- (n2);
\draw[arr] (n2) -- (n3);
\draw[arr] (n3) -- (n4);
\draw[arr] (n4.south) -- ++(0,-0.34) -| (n5.north);
\draw[arr] (n5) -- (n6);
\draw[arr] (n6) -- (n7);
\draw[arr] (n7) -- (n8);

\node[draw=black!50, fill=blue!4, rounded corners=2pt, minimum width=0.38cm, minimum height=0.25cm, anchor=west] (lg1) at ([xshift=-1.4cm,yshift=-0.42cm]n5.south) {};
\node[right=0.14cm of lg1, font=\scriptsize, anchor=west] {Eras 1--2: Pre-2022 Baseline \& Early Adoption (2018--2024)};
\node[draw=red!65!black, fill=red!4, rounded corners=2pt, minimum width=0.38cm, minimum height=0.25cm, anchor=west] (lg2) at ([xshift=8.75cm]lg1.west) {};
\node[right=0.14cm of lg2, font=\scriptsize, anchor=west] {Era 3 \& Action: Current Reality \& 2026 Plan (2025--2026)};
\end{tikzpicture}%
}
\caption{Chronological roadmap of IT careers across the four years around ChatGPT's launch: from the pre-2022 apprenticeship ladder and 2022--2023 post-COVID layoff wave to 2025--2026 quality debt, AI-washing, Sri Lanka's dual shock, and 2026 career pivots.}
\label{fig:roadmap}
\end{figure}
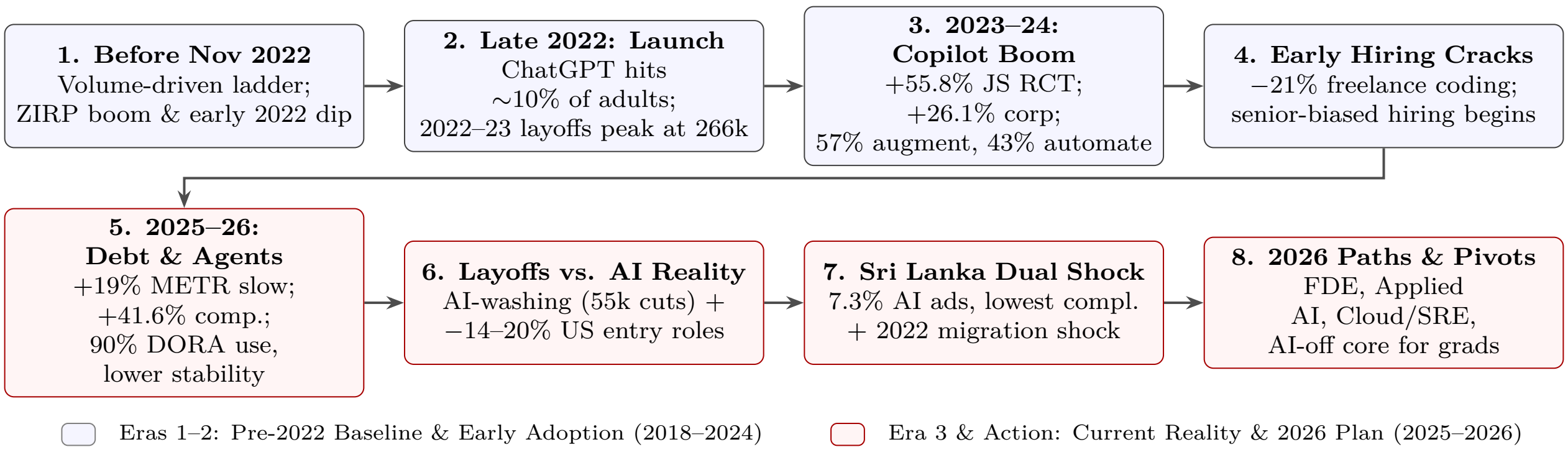

\section{Introduction}

\subsection{Motivation: Separating Observed Evidence from Hype}
When ChatGPT reached mainstream developers in November 2022, opinions about IT careers quickly split into two extremes. One side argued that software engineering would disappear within a few years; the other claimed coding assistants would double output with little downside. Checking what actually happened between late 2022 and December 2026 requires looking past surveys of opinion toward randomized trials, payroll records, real GitHub repositories, macroeconomic layoff trackers, regional economic data, and transparent usage studies from the AI labs themselves.

This review tracks \emph{how} changes in daily coding work and post-pandemic economics turned into real shifts in hiring, job titles, and career transitions (Fig.~\ref{fig:roadmap}). Our main finding is straightforward: generative AI did not wipe out software employment across the board. It arrived right after a pandemic-era overhiring bubble burst, made syntax cheap, reduced demand for routine starter tickets, and pushed employers to expect more system thinking, verification, client deployment skill, and cloud fluency on day one. Those effects also look very different in Colombo than they do in San Francisco or Copenhagen.

\subsection{Evaluation Rubric and Chronological Taxonomy}
We judge each source using four practical criteria: (1)~\emph{Causal Strength} (favoring randomized controlled trials, difference-in-differences designs, and administrative payroll panels over opinion polls), (2)~\emph{Production Realism} (separating small greenfield lab tasks from large multi-year codebases), (3)~\emph{Regional Grounding} (distinguishing U.S. and European evidence from South Asia and Sri Lanka), and (4)~\emph{Career Actionability} (tying numbers directly to hiring roles, working-engineer pivots, and undergraduate skills).

We organize the paper chronologically around ChatGPT's November 2022 launch:
\begin{enumerate}
    \item \textbf{Before ChatGPT ($<$Nov 2022):} The volume-driven career ladder, where junior CRUD, QA, and support jobs doubled as paid training.
    \item \textbf{Right After ChatGPT (Late 2022--2024):} Fast adoption, early lab speedups, first freelance drops, and the start of senior-biased hiring.
    \item \textbf{The Current Reality (2025--2026):} Quality debt, coding agents, delivery stability gaps, U.S. junior compression, and Sri Lanka's dual shock.
    \item \textbf{Post-COVID Overhiring vs. AI Layoffs:} Separating the 2022--2023 ZIRP overhiring correction and ``AI-washing'' from real AI substitution.
    \item \textbf{2026 Demanding Roles \& Undergraduate Plan:} Surging roles including Forward Deployed Engineering (FDE), ideal grad entry, and a four-year roadmap.
    \item \textbf{New Career Paths for Current SWEs:} Five practical transition tracks compared against traditional software engineering.
\end{enumerate}

\subsection{Multi-Source Discovery, Lab Reports, and Provenance}
To avoid missing major work in any single index, we combined five evidence streams covering 2022--2026: (a)~a Consensus literature screening of 257,594 papers (402 eligible, 100 included, 47 cited), (b)~authenticated Google Science OpenAlex sweeps filtered for peer review and citation count ($\text{citations} > 4$, relaxed only for Sri Lanka and 2025--2026 frontier studies including MLOps and LLMOps), (c)~arXiv searches across \texttt{cs.SE}, \texttt{cs.CY}, \texttt{cs.AI}, and \texttt{econ.GN}, (d)~institutional and market reports (World Bank, SLASSCOM/ICTA, WEF, Stack Overflow, GitHub, Forrester, Layoffs.fyi, Challenger, Gray \& Christmas, and Revealera/Indeed), and (e)~four primary empirical reports published by Anthropic~\cite{handa2025anthropic,massenkoff2026anthropic}, Google Cloud DORA~\cite{dora2025ai}, and OpenAI with Harvard University~\cite{chatterji2025chatgpt}. In total, 62 curated entries (39 with open-access PDFs attached) sit in Zotero collection \texttt{E9V53K9V}, and 51 references are cited here. Ten open-access empirical papers (372 pages, 58 tables, 61 figures) also went through full-text extraction and quote-and-bounding-box verification, producing \textbf{77 verified empirical records (0 rejected)}.

\section{Before ChatGPT (\texorpdfstring{$<$}{<}Nov 2022): The Volume-Driven IT Career Ladder}

Before November 2022, most software teams grew by hiring juniors to clear well-defined starter tasks. Think of a traditional IT department as an apprenticeship workshop: newcomers learned how production software works by shaping simple parts first (CRUD endpoints, static frontend pages, repetitive manual test scripts, and Tier-1 support tickets) before senior engineers handed them load-bearing architecture decisions. During the 2020--2021 remote-work boom, global demand for web developers, manual QA testers, and junior engineers climbed quickly under near-zero interest rates, then cooled during the 2022 interest-rate hikes and post-pandemic hiring corrections.

Sri Lanka entered late 2022 on a very different economic footing. Using monthly ARDL modeling from 2010 to 2025, Kandewatta and Rajkumar (2026)~\cite{kandewatta2026exports} show that Sri Lankan IT/ITES exports grew steadily into a major external-sector stabilizer during the balance-of-payments crisis, reaching \$1.5B--\$1.64B in export earnings with a workforce of over 175,000 people and roughly 17,000 annual computing graduates per SLASSCOM and ICTA~\cite{slasscom2025}. That graduate supply had largely closed Sri Lanka's old headcount shortage.

Yet just months before ChatGPT arrived, the 2022 macroeconomic crisis hit hard. Kaluarachchi and Jayathilaka (2024)~\cite{kaluarachchi2024brain} document a $-7.8\%$ drop in real GDP in 2022 alongside a jump to 311,056 foreign employment departures (+4.6\% in the professional tier). Their VECM analysis estimates a long-run coefficient of 9.232 for higher education (10\% significance level), alongside Granger Wald causality from graduate counts to migration ($p = 0.0017$). In plain terms, Sri Lanka was losing experienced engineers and mentors right before AI tools changed the value of junior coding.

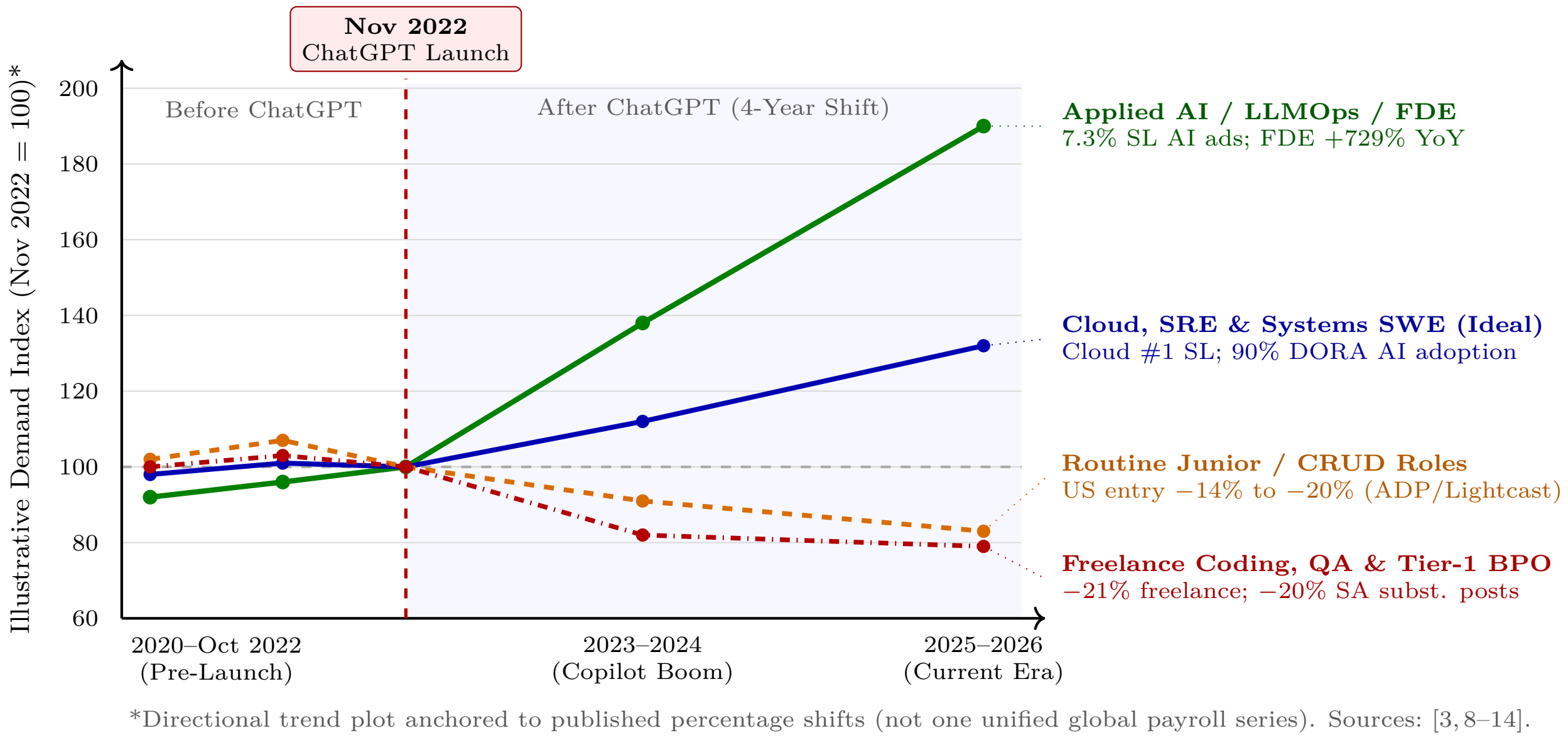
\begin{figure}[t]
\centering
\resizebox{\textwidth}{!}{%
\begin{tikzpicture}[
    x=1cm, y=1cm,
    arr/.style={-{Stealth[length=2mm]}, thick, draw=black!75},
    lbl/.style={font=\scriptsize, align=left, anchor=west}
]
\fill[blue!3] (3.5,0) rectangle (10.0,5.65);

\foreach \val/\yy in {60/0.0, 80/0.8, 100/1.6, 120/2.4, 140/3.2, 160/4.0, 180/4.8, 200/5.6} {
    \draw[gray!28, thin] (0.5,\yy) -- (10.0,\yy);
    \node[font=\scriptsize, anchor=east] at (0.38,\yy) {\val};
}
\draw[gray!65, dashed, thick] (0.5,1.6) -- (10.0,1.6);

\draw[thick, ->] (0.5,0) -- (10.25,0);
\draw[thick, ->] (0.5,0) -- (0.5,5.9);

\draw[red!70!black, dashed, line width=1pt] (3.5,0) -- (3.5,5.7);
\node[fill=red!8, draw=red!60!black, rounded corners=2pt, font=\scriptsize, align=center] at (3.5,6.12) {\textbf{Nov 2022}\\ChatGPT Launch};

\node[font=\scriptsize, color=black!65] at (2.0,5.38) {Before ChatGPT};
\node[font=\scriptsize, color=black!65] at (6.75,5.38) {After ChatGPT (4-Year Shift)};

\node[font=\scriptsize, align=center] at (1.5,-0.45) {2020--Oct 2022\\(Pre-Launch)};
\node[font=\scriptsize, align=center] at (6.0,-0.45) {2023--2024\\(Copilot Boom)};
\node[font=\scriptsize, align=center] at (9.6,-0.45) {2025--2026\\(Current Era)};

\node[rotate=90, font=\footnotesize] at (-0.55,2.85) {Illustrative Demand Index (Nov 2022 = 100)*};

\draw[green!50!black, line width=1.6pt] (0.8,1.28) -- (2.2,1.44) -- (3.5,1.60) -- (6.0,3.12) -- (9.6,5.20);
\foreach \x/\y in {0.8/1.28, 2.2/1.44, 3.5/1.60, 6.0/3.12, 9.6/5.20} {
    \fill[green!50!black] (\x,\y) circle (2.2pt);
}
\draw[green!50!black, thin, dotted] (9.6,5.20) -- (10.25,5.20);
\node[lbl, color=green!35!black] at (10.3,5.20) {\textbf{Applied AI / LLMOps / FDE}\\7.3\% SL AI ads; FDE +729\% YoY};

\draw[blue!70!black, line width=1.5pt] (0.8,1.52) -- (2.2,1.64) -- (3.5,1.60) -- (6.0,2.08) -- (9.6,2.88);
\foreach \x/\y in {0.8/1.52, 2.2/1.64, 3.5/1.60, 6.0/2.08, 9.6/2.88} {
    \fill[blue!70!black] (\x,\y) circle (2.0pt);
}
\draw[blue!70!black, thin, dotted] (9.6,2.88) -- (10.25,2.95);
\node[lbl, color=blue!60!black] at (10.3,2.95) {\textbf{Cloud, SRE \& Systems SWE (Ideal)}\\Cloud \#1 SL; 90\% DORA AI adoption};

\draw[orange!85!black, dashed, line width=1.45pt] (0.8,1.68) -- (2.2,1.88) -- (3.5,1.60) -- (6.0,1.24) -- (9.6,0.92);
\foreach \x/\y in {0.8/1.68, 2.2/1.88, 3.5/1.60, 6.0/1.24, 9.6/0.92} {
    \fill[orange!85!black] (\x,\y) circle (2.0pt);
}
\draw[orange!85!black, thin, dotted] (9.6,0.92) -- (10.25,1.48);
\node[lbl, color=orange!70!black] at (10.3,1.48) {\textbf{Routine Junior / CRUD Roles}\\US entry $-$14\% to $-$20\% (ADP/Lightcast)};

\draw[red!70!black, dashdotted, line width=1.4pt] (0.8,1.60) -- (2.2,1.72) -- (3.5,1.60) -- (6.0,0.88) -- (9.6,0.76);
\foreach \x/\y in {0.8/1.60, 2.2/1.72, 3.5/1.60, 6.0/0.88, 9.6/0.76} {
    \fill[red!70!black] (\x,\y) circle (2.0pt);
}
\draw[red!70!black, thin, dotted] (9.6,0.76) -- (10.25,0.42);
\node[lbl, color=red!65!black] at (10.3,0.42) {\textbf{Freelance Coding, QA \& Tier-1 BPO}\\$-$21\% freelance; $-$20\% SA subst. posts};

\node[font=\scriptsize, color=black!65, anchor=west] at (0.45,-1.08) {*Directional trend plot anchored to published percentage shifts (not one unified global payroll series). Sources: \cite{worldbank2025jobs,robbes2026agentic,amarasooriya2024ict,dora2025ai,westby2026entry,brynjolfsson2026canaries,demirci2025freelance,chiu2025fde}.};
\end{tikzpicture}%
}
\caption{Chronological IT career demand shift across three eras: before ChatGPT ($<$Nov 2022), right after launch (2023--2024), and the current era (2025--2026). The baseline is normalized to 100 at November 2022 to illustrate divergence between surging AI/cloud/FDE roles and compressed routine tracks.}
\label{fig:career_plot}
\end{figure}

\section{Right After ChatGPT Launched (Late 2022--2024): The Copilot Boom and First Hiring Cracks}

Figure~\ref{fig:career_plot} plots how career tracks split once generative AI entered everyday workflows after November 2022. Two years after launch, adoption spread faster than almost any prior developer tool, yet benefits and pressures did not land evenly.

\subsection{Rapid Adoption and Early Controlled Speedups}
Early lab and field experiments reported strong time savings on self-contained tasks. Peng et al. (2023)~\cite{peng2023copilot} ran a controlled trial with GitHub Copilot ($n=95$; 70 completers, largely India and Pakistan freelancers) building a JavaScript HTTP server and found \textbf{55.8\% faster} completion with a non-significant +7 percentage-point rise in success (95\% CI $[-0.11, 0.25]$; participants guessed they saved only 35\%). In a Google enterprise trial ($n=96$), Paradis et al. (2025)~\cite{paradis2025enterprise} measured roughly \textbf{21\% shorter} task times using an internal coding assistant. Pooling three corporate field trials across 4,867 developers, Cui et al. (2026)~\cite{cui2026highskilled} estimated \textbf{+26.08\% more completed tasks}, with larger gains among less-experienced staff. Outside software code, Brynjolfsson et al. (2025)~\cite{brynjolfsson2025work} found a 15\% productivity lift across 5,172 customer-support agents, matching Eloundou et al.'s (2024)~\cite{eloundou2024gpts} prediction that language-heavy tasks face broad LLM exposure. Mapping 395 research articles from 2017 to January 2024, Hou et al. (2024)~\cite{hou2024llm4se} document how rapidly LLM applications expanded across code generation, testing, debugging, and maintenance tasks.

Data directly from OpenAI and Anthropic clarify how people actually used these tools. In NBER Working Paper 34255, Chatterji et al. (2025)~\cite{chatterji2025chatgpt} tracked ChatGPT from November 2022 through July 2025, when usage reached roughly 10\% of global adults, with the fastest growth occurring in lower-income countries. Non-work messages grew from 53\% to over 70\% of traffic, and nearly 80\% of consumer chats fell into practical guidance, seeking information, and writing. Direct computer programming made up only about 4.2\% of general consumer ChatGPT messages, showing that professional coding quickly moved out of general chatboxes into specialized IDEs, repository assistants, and coding agents.

Anthropic's Economic Index confirms how central software work is inside dedicated developer and enterprise usage. Handa et al. (2025)~\cite{handa2025anthropic} mapped over 4 million anonymized Claude conversations onto U.S. O*NET tasks and found that software development and writing together account for nearly half of all usage. Roughly 36\% of occupations already use AI for at least a quarter of their tasks, while only about 4\% use it across 75\% or more. Importantly, usage split into \textbf{57\% augmentation} (humans iterating, debugging, and learning with AI) and \textbf{43\% automation} (direct task delegation). On the developer psychology side, Russo (2024)~\cite{russo2024adoption} found that workflow compatibility ($\beta = 0.536$) drove adoption far more strongly than raw views of the technology ($\beta = 0.155$), while 25\% of surveyed engineers worried about job security and 16\% warned of junior complacency.

\subsection{First Hiring Cracks and Institutional Buffers}
The first visible labor-market drop appeared in short-term contract work before it showed up in salaried roles. Demirci et al. (2025)~\cite{demirci2025freelance} tracked online freelancing platforms and measured a \textbf{21\% drop} in writing and coding job posts (plus 17\% in image creation) after ChatGPT's launch, while surviving gigs grew more complex and paid higher rates. Inside salaried U.S. firms, Hosseini Maasoum and Lichtinger (2025)~\cite{hosseini2025seniority} examined 65 million workers across more than 280,000 companies and documented the start of seniority-biased hiring deceleration: firms kept senior engineers and slowed junior intake.

Global repository data explain why seniors gained an edge. In \emph{Science}, Daniotti et al. (2026)~\cite{daniotti2026diffusion} analyzed over 30 million GitHub commits from 170,000 developers across six countries (including 100,097 U.S. users in the user-quarter panel) through late 2024. Although newcomers adopted AI coding faster than veterans (37\% vs. 27\% in the U.S.), the 3.6\% quarterly commit increase at 29\% AI adoption (valued at \$23B--\$38B per year in the U.S., with U.S. Python reaching 28.6\% AI-generated functions vs. 20\% in India) went mainly to experienced developers (+6.2\% for $\ge$6 years of tenure), with no statistically significant gain for juniors.

At the same time, European population registers urge caution against assuming one outcome everywhere. Two-year tax-and-earnings studies in \textbf{Denmark} (Humlum and Vestergaard, 2025~\cite{humlum2025still}, ruling out aggregate earnings or hours drops larger than 2\%), \textbf{Finland} (Kauhanen and Rouvinen, 2025~\cite{kauhanen2025finland}), and \textbf{Norway} (Facius and Iacono, 2026~\cite{facius2026norway}) all found null aggregate displacement over the first two years. Lambert and Schindler (2026)~\cite{lambert2026broken} also show that remote-work (WFH) exposure absorbs much of the apparent early-career AI drop when modeled jointly, backing Frank et al.'s (2026)~\cite{frank2026exposed} rule that exposure scores are inputs for analysis, never standalone job-loss predictions.

\section{The Current Reality (2025--2026): Quality Debt, Agentic Coding, and Sri Lanka's Dual Shock}

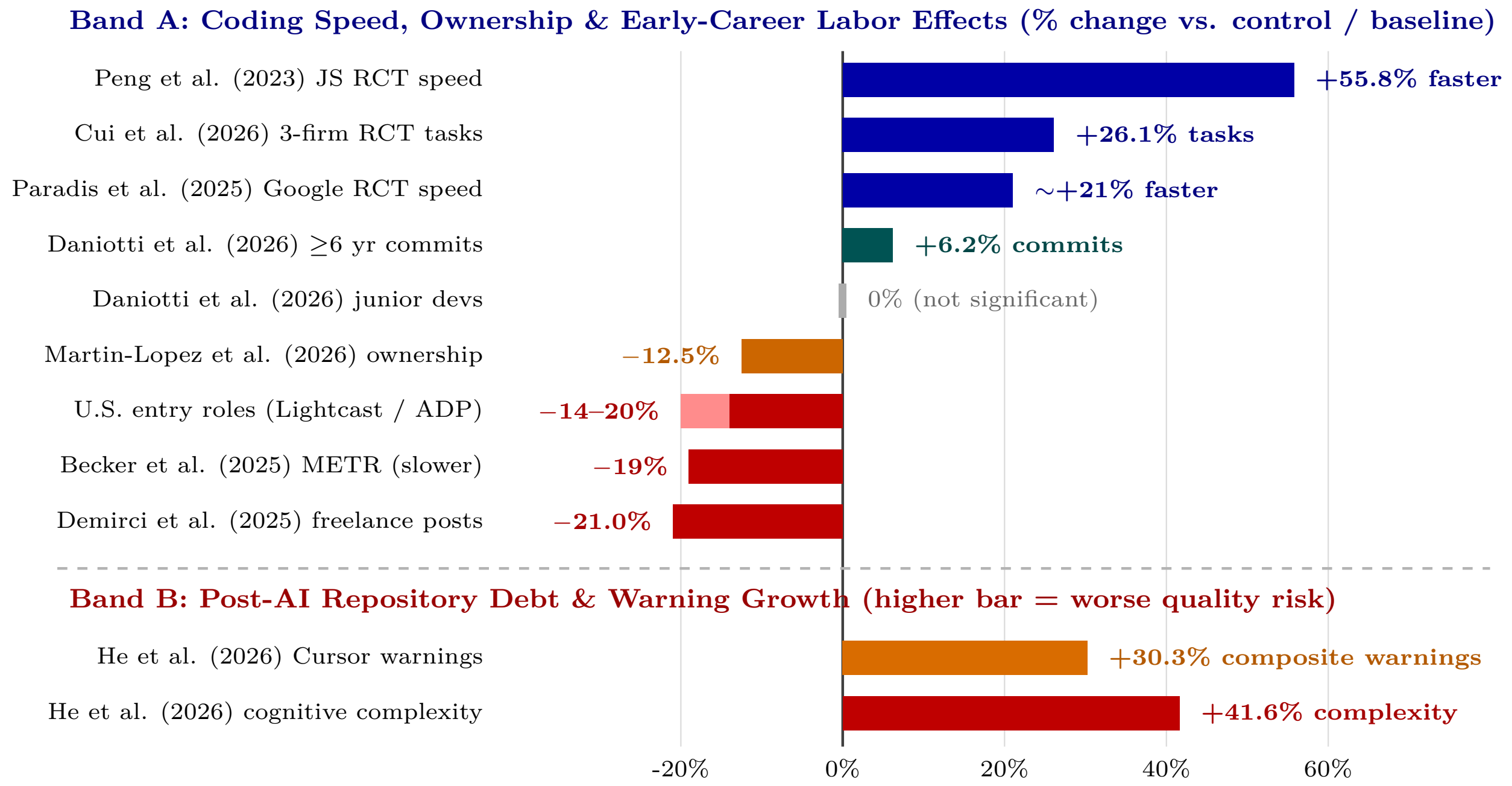
\begin{figure}[t]
\centering
\resizebox{\textwidth}{!}{%
\begin{tikzpicture}[x=1cm, y=1cm]
\foreach \pct in {-20, 0, 20, 40, 60} {
    \pgfmathsetmacro{\xx}{9.1 + \pct*0.085}
    \draw[gray!28, thin] (\xx,-0.75) -- (\xx,6.55);
    \node[font=\scriptsize] at (\xx,-0.98) {\pct\%};
}
\draw[black!75, thick] (9.1,-0.75) -- (9.1,6.55);

\node[font=\footnotesize, anchor=west, color=blue!50!black] at (0.85,6.85) {\textbf{Band A: Coding Speed, Ownership \& Early-Career Labor Effects (\% change vs. control / baseline)}};

\node[font=\scriptsize, anchor=east] at (5.45,6.25) {Peng et al. (2023) JS RCT speed};
\fill[blue!65!black] (9.1,6.07) rectangle (13.843,6.43);
\node[font=\scriptsize, anchor=west, color=blue!50!black] at (13.94,6.25) {\textbf{+55.8\% faster}};

\node[font=\scriptsize, anchor=east] at (5.45,5.67) {Cui et al. (2026) 3-firm RCT tasks};
\fill[blue!65!black] (9.1,5.49) rectangle (11.318,5.85);
\node[font=\scriptsize, anchor=west, color=blue!50!black] at (11.42,5.67) {\textbf{+26.1\% tasks}};

\node[font=\scriptsize, anchor=east] at (5.45,5.09) {Paradis et al. (2025) Google RCT speed};
\fill[blue!65!black] (9.1,4.91) rectangle (10.885,5.27);
\node[font=\scriptsize, anchor=west, color=blue!50!black] at (10.99,5.09) {\textbf{$\sim$+21\% faster}};

\node[font=\scriptsize, anchor=east] at (5.45,4.51) {Daniotti et al. (2026) $\ge$6 yr commits};
\fill[teal!65!black] (9.1,4.33) rectangle (9.627,4.69);
\node[font=\scriptsize, anchor=west, color=teal!55!black] at (9.73,4.51) {\textbf{+6.2\% commits}};

\node[font=\scriptsize, anchor=east] at (5.45,3.93) {Daniotti et al. (2026) junior devs};
\fill[gray!65] (9.06,3.75) rectangle (9.14,4.11);
\node[font=\scriptsize, anchor=west, color=black!60] at (9.24,3.93) {0\% (not significant)};

\node[font=\scriptsize, anchor=east] at (5.45,3.35) {Martin-Lopez et al. (2026) ownership};
\fill[orange!80!black] (8.038,3.17) rectangle (9.1,3.53);
\node[font=\scriptsize, anchor=east, color=orange!70!black] at (7.94,3.35) {\textbf{$-$12.5\%}};

\node[font=\scriptsize, anchor=east] at (5.45,2.77) {U.S. entry roles (Lightcast / ADP)};
\fill[red!45] (7.400,2.59) rectangle (9.1,2.95);
\fill[red!75!black] (7.910,2.59) rectangle (9.1,2.95);
\node[font=\scriptsize, anchor=east, color=red!65!black] at (7.30,2.77) {\textbf{$-$14--20\%}};

\node[font=\scriptsize, anchor=east] at (5.45,2.19) {Becker et al. (2025) METR (slower)};
\fill[red!75!black] (7.485,2.01) rectangle (9.1,2.37);
\node[font=\scriptsize, anchor=east, color=red!65!black] at (7.39,2.19) {\textbf{$-$19\%}};

\node[font=\scriptsize, anchor=east] at (5.45,1.61) {Demirci et al. (2025) freelance posts};
\fill[red!75!black] (7.315,1.43) rectangle (9.1,1.79);
\node[font=\scriptsize, anchor=east, color=red!65!black] at (7.22,1.61) {\textbf{$-$21.0\%}};

\draw[gray!60, dashed, thick] (0.85,1.12) -- (15.9,1.12);

\node[font=\footnotesize, anchor=west, color=red!60!black] at (0.85,0.78) {\textbf{Band B: Post-AI Repository Debt \& Warning Growth (higher bar = worse quality risk)}};

\node[font=\scriptsize, anchor=east] at (5.45,0.18) {He et al. (2026) Cursor warnings};
\fill[orange!85!black] (9.1,0.00) rectangle (11.672,0.36);
\node[font=\scriptsize, anchor=west, color=orange!70!black] at (11.77,0.18) {\textbf{+30.3\% composite warnings}};

\node[font=\scriptsize, anchor=east] at (5.45,-0.40) {He et al. (2026) cognitive complexity};
\fill[red!75!black] (9.1,-0.58) rectangle (12.639,-0.22);
\node[font=\scriptsize, anchor=west, color=red!65!black] at (12.74,-0.40) {\textbf{+41.6\% complexity}};
\end{tikzpicture}%
}
\caption{Diverging empirical summary comparing Band A (coding speedups, ownership loss, and early-career labor contraction) with Band B (static-analysis warning and cognitive complexity growth after Cursor AI adoption).}
\label{fig:prod_bar}
\end{figure}

By 2025 and 2026, two new facts became hard to ignore: faster code generation often brought hidden maintenance costs, and hiring pressure moved squarely into entry-level salaried software pipelines. Figure~\ref{fig:prod_bar} compares speed and labor effects directly against post-AI repository debt.

\subsection{Speed Without Stability: Lab-to-Field Gap and Coding Agents}
Synthesizing 23 studies (27 effect sizes), Maier et al. (2026)~\cite{maier2026meta} show that large laboratory speedups ($g = 0.73$) fade to non-significant levels in enterprise ($g = 0.19$, $p = 0.448$) and open-source ($g = 0.01$, $p = 0.975$) codebases, giving an overall pooled productivity effect of $g = 0.33$. In a field trial of 16 experienced open-source maintainers solving 246 real issues with Cursor Pro and Claude 3.5/3.7 Sonnet, Becker et al. (2025, METR)~\cite{becker2025metr} measured a \textbf{19\% slowdown} (under 44\% suggestion acceptance), even though developers predicted a 24\% speedup and economics and ML experts predicted 39\% and 38\% speedups.

Why does code get written faster without teams always shipping faster? Speeding up code generation without stronger tests and review works like speeding up a factory conveyor belt without adding a better inspector: output climbs right away, yet defects and rework stack up downstream. Using matched difference-in-differences and GMM models on GitHub repositories, He et al. (2026)~\cite{he2026cursor} find that Cursor AI adoption pushes lines added up 28.58\%, raises composite SonarQube static-analysis warnings (combining reliability, maintainability, and security issues) by \textbf{30.26\%}, and lifts cognitive complexity by \textbf{41.64\%}. They estimate that doubling cognitive complexity later cuts development velocity by 64.5\%. In a controlled lab study ($n=69$), Martin-Lopez et al. (2026)~\cite{martinlopez2026understanding} saw higher task completeness paired with a \textbf{12.5\% drop} in developer code ownership and comprehension.

Google's \emph{2025 DORA State of AI-Assisted Software Development Report}~\cite{dora2025ai}, surveying nearly 5,000 technology professionals globally, matches these repository metrics at organizational scale. Daily AI adoption reached \textbf{90\%} (median 2 hours per day), with over 80\% reporting higher individual productivity and 59\% reporting a positive effect on code quality, yet 30\% still report little to no trust in AI-generated code. More importantly, while mature AI use showed a positive link with delivery throughput, it kept a \textbf{negative link with software delivery stability}. DORA treats AI as a team amplifier: teams with quality internal platforms, loosely coupled architecture, small batch sizes, and automated tests gain reliable speed, while weak systems just ship instability faster.

During 2025--2026, tooling also shifted from autocomplete toward autonomous coding agents (such as Claude Code, Codex, and Copilot agents) and multi-agent software development workflows reviewed by He, Treude, and Lo (2025)~\cite{he2025multiagent}. Robbes et al. (2026)~\cite{robbes2026agentic} find coding-agent adoption in 22.2\%--28.66\% of GitHub repositories, concentrated in newer projects (26.37\% in $\le$1-year repos vs. 7.96\% in 11+-year repos). Agent-assisted commits add a median of 31 lines versus 11 lines for human-only commits (2.8$\times$ more median added lines), with Claude Code commits aimed at \texttt{feat} (35.7\%), \texttt{fix} (29.9\%), and \texttt{chore} (7.1\%). Industry surveys confirm this tension: Stack Overflow~\cite{stackoverflow2025} reports 80\%--84\% developer AI use alongside under 30\% firm trust in accuracy, and GitHub Octoverse~\cite{github2025octoverse} shows TypeScript overtaking Python by contributor count as teams turn to strict static typing to catch unpredictable LLM errors. Table~\ref{tab:productivity} summarizes these core productivity and quality studies.

\begin{table}[t]
\centering
\caption{Productivity, Quality Debt, and Stability Across Empirical AI Coding Studies (2023--2026)}
\label{tab:productivity}
\resizebox{\textwidth}{!}{%
\footnotesize
\setlength{\tabcolsep}{4pt}
\begin{tabular}{@{}>{\raggedright\arraybackslash}p{2.9cm}>{\raggedright\arraybackslash}p{3.2cm}>{\raggedright\arraybackslash}p{3.1cm}>{\raggedright\arraybackslash}p{3.8cm}>{\raggedright\arraybackslash}p{3.5cm}@{}}
\toprule
\textbf{Study (Venue, Year)} & \textbf{Design \& Sample} & \textbf{Tool / Setting} & \textbf{Headline Metric} & \textbf{Quality / Limit Note} \\
\midrule
Peng et al. (arXiv, 2023)~\cite{peng2023copilot} & Controlled RCT ($n=95$; 70 completers) & GitHub Copilot; greenfield JS HTTP server & \textbf{55.8\% faster}; +7\,pp success (n.s.); 35\% self-est. & Upwork freelancers (mostly IN/PK) \\
Cui et al. (\emph{Mgmt. Sci.}, 2026)~\cite{cui2026highskilled} & Pooled field RCTs (4,867 devs, 3 firms) & GitHub Copilot; corporate workflows & \textbf{+26.08\%} completed tasks & Larger lift for junior staff \\
Paradis et al. (ICSE-SEIP, 2025)~\cite{paradis2025enterprise} & Enterprise RCT ($n=96$ Google engineers) & Internal AI coding assistant & \textbf{$\sim$21\%} shorter task time & Single-firm internal tasks \\
Google DORA (Report, 2025)~\cite{dora2025ai} & Global survey ($\sim$5,000 tech pros) & Daily AI-assisted software delivery & \textbf{90\% use}; $>$80\% indiv. lift; 2\,hr/day & \textbf{Negative stability} link; 30\% low trust \\
Maier et al. (arXiv, 2026)~\cite{maier2026meta} & Meta-analysis (23 studies, 27 effects) & GenAI coding \& learning tools & \textbf{$g=0.33$} overall ($0.73$ lab; $0.19$ ent., $0.01$ OSS) & Learning $g=0.14$ (n.s.); $g{=}{-}0.06$ exam (n.s.) \\
Daniotti et al. (\emph{Science}, 2026)~\cite{daniotti2026diffusion} & 170k devs; 100k US regression panel & Diffused AI Python code (end-2024) & \textbf{28.6\%} US AI funcs; +3.6\% commits & \textbf{+6.2\%} for $\ge$6\,yr devs; null junior gain \\
He et al. (MSR, 2026)~\cite{he2026cursor} & Matched DiD + GMM (GitHub OSS) & Cursor AI repo adoption (SonarQube) & +28.58\% lines; \textbf{+30.26\%} comp. warn.; \textbf{+41.64\%} comp. & Doubling comp. cuts velocity \textbf{$-$64.5\%} \\
Becker et al. (METR, 2025)~\cite{becker2025metr} & Wild RCT (16 devs, 246 issues) & Cursor Pro + Claude 3.5/3.7 Sonnet & \textbf{+19\% slower} ($<$44\% accept) & Devs $-$24\%; econ $-$39\%, ML $-$38\% \\
Martin-Lopez et al. (IEEE TSE, 2026)~\cite{martinlopez2026understanding} & Lab experiment ($n=69$ devs) & AI coding assistants & Higher task completeness & \textbf{$-$12.5\%} code ownership / comprehension \\
\bottomrule
\end{tabular}%
}
\end{table}

\subsection{Entry-Level Compression vs. Aggregate Employment}
Today's labor evidence points to an entry-level hiring squeeze instead of mass senior layoffs:
\begin{itemize}
    \item \textbf{U.S. Payroll and Hiring Flows:} Using ADP payroll records, Brynjolfsson et al. (2026)~\cite{brynjolfsson2026canaries} find employment for ages 22--25 in highly AI-exposed jobs (centered on software developers) fell about \textbf{19\%--20\%} relative to late-2022 peaks and less-exposed peers. Meng and Chen (2026)~\cite{meng2026young} measure a QWI triple-difference drop of $-0.178$ log points (ages 22--24 vs. 35--44; sector-level randomization inference $p = 0.121$), close to the 2008--09 recession benchmark ($-0.193$), with $-0.148$ log points attributable to fewer quarter-end-retained hires (and a separate, imprecise $-0.027$ log-point estimate for new-hire monthly earnings; SE $0.017$).
    \item \textbf{Global Multi-Firm and Posting Shifts:} Across 41 countries (1.25B job postings, 154M employment records), Chandar and Klein Teeselink (2026)~\cite{chandar2026countries} show AI-adopting firms lowered their junior share mainly by growing senior staff. In U.S. Lightcast postings, Westby et al. (2026)~\cite{westby2026entry} measure a \textbf{14\%--15\% relative drop} in junior versus senior software vacancies as firms remove starter boilerplate tasks and raise experience expectations.
    \item \textbf{Anthropic's Observed Exposure Check:} Massenkoff and McCrory (2026)~\cite{massenkoff2026anthropic} propose ``observed exposure,'' combining theoretical LLM ability with real Claude and API work usage. Think of theoretical capability like an engine's speed on a test bench; real companies drive slower because compliance rules, legacy code, and security reviews limit how fast they deploy it. Actual deployment remains well below theoretical ceilings. Consistent with Nordic registers, they find no systematic jump in aggregate unemployment since late 2022, though they report early signs of slower hiring for younger workers entering heavily exposed jobs.
\end{itemize}

\subsection{Global vs. Sri Lanka Today (2025--2026)}
Table~\ref{tab:global_sl} sets Sri Lanka beside high-income economies and South Asian peers. According to the World Bank's \emph{South Asia Development Update (October 2025)}~\cite{worldbank2025jobs}, Sri Lanka posts South Asia's highest share of white-collar AI-skill job postings (\textbf{7.3\%} vs. India's 5.8\%; regional average rose from 2.9\% to 6.5\% over 2023--2025) and ranks \textbf{second per capita} in ChatGPT use. At the same time, it records the region's \textbf{lowest AI--human complementarity} among exposed roles. Across South Asia, monthly listings for the most replaceable white-collar jobs fell about 20\% after ChatGPT.

Local empirical studies clarify what this looks like among Sri Lankan computing undergraduates and IT staff. Surveying 157 first- and fourth-year computing undergraduates (105 CS, 52 IS) at the University of Colombo School of Computing (UCSC), Weerasinghe et al. (2026)~\cite{weerasinghe2026llm} find 56.06\% (88/157) daily-workflow LLM use and 94.9\% reliance on assessed tasks, paired with 54.78\% manual line-by-line verification effort. Seniority clearly matters: 80.77\% of fourth-year cohorts recognized human domain-rule advantages versus only 46.56\% of first-year students. Surveying 177 Sri Lankan IT professionals, Ranatunga et al. (2025)~\cite{ranatunga2025cognitive} likewise find faster execution alongside real risks that heavy AI reliance weakens critical thinking and attention to detail.

\begin{table}[t]
\centering
\caption{Global/High-Income vs. South Asia Peers vs. Sri Lanka IT-BPM Ecosystem (2022--2026)}
\label{tab:global_sl}
\resizebox{\textwidth}{!}{%
\footnotesize
\setlength{\tabcolsep}{4pt}
\begin{tabular}{@{}>{\raggedright\arraybackslash}p{2.7cm}>{\raggedright\arraybackslash}p{4.3cm}>{\raggedright\arraybackslash}p{3.9cm}>{\raggedright\arraybackslash}p{5.5cm}@{}}
\toprule
\textbf{Dimension} & \textbf{Global / High-Income (US, EU, Nordic)} & \textbf{South Asia Peers (IN, BD, PK)} & \textbf{Sri Lanka (2022--2026)} \\
\midrule
White-Collar AI Postings & Fast growth; skewed to senior/hybrid AI roles & India 5.8\%; region rose 2.9\%$\rightarrow$6.5\% (2023--25) & \textbf{7.3\%}, highest share in South Asia (World Bank, Oct 2025)~\cite{worldbank2025jobs} \\
AI Tool Adoption / Use & 90\% DORA~\cite{dora2025ai}; 80--84\% SO vs. $<$30\% trust~\cite{stackoverflow2025}; 28.6\% US Python~\cite{daniotti2026diffusion} & India 20\% AI Python~\cite{daniotti2026diffusion}; 55.8\% RCT~\cite{peng2023copilot} & \textbf{\#2 ChatGPT/capita}~\cite{worldbank2025jobs}; 56.06\% daily UCSC undergrad LLM use~\cite{weerasinghe2026llm} \\
Complementarity \& Risk & Senior lift (+6.2\% commits); null DK/FI/NO totals & $\sim$15\% complemented; $-$20\% substitutable posts & \textbf{Lowest AI--human complementarity} in South Asia~\cite{worldbank2025jobs} \\
Macro \& Migration Shock & 2022--23 rate hikes \& post-COVID overhiring & Lower acute BOP disruption; cyclical cooling & \textbf{$-$7.8\% GDP (2022)}; 311,056 departures (+4.6\% prof.); VECM 9.232 (10\% sig.); Granger $p{=}0.0017$~\cite{kaluarachchi2024brain} \\
ICT-BPM Scale \& Resilience & Deep domestic product \& R\&D markets & Multi-million IT-BPM delivery hubs & \textbf{\$1.5B--\$1.64B} exports (BOP stabilizer~\cite{kandewatta2026exports}); 175k+ staff; $\sim$17k grads/yr~\cite{slasscom2025} \\
Verification \& Cognition & $-$12.5\% ownership~\cite{martinlopez2026understanding}; +41.6\% comp.~\cite{he2026cursor} & Few causal local SWE panels & 54.78\% verify line-by-line; 4Y 80.77\% vs. 1Y 46.56\%~\cite{weerasinghe2026llm}; overreliance risk~\cite{ranatunga2025cognitive} \\
\bottomrule
\end{tabular}%
}
\end{table}

\section{Did Post-COVID Overhiring Cause Current Layoffs, or Was It AI?}

It is easy to blame every tech layoff since 2022 on ChatGPT. The timing and macro data show a two-step cause: post-COVID overhiring and rising interest rates started the layoffs months \emph{before} ChatGPT existed, and generative AI then shaped which roles stayed open once hiring budgets recovered. Think of the 2022--2023 layoff wave like a restaurant that doubled its kitchen staff for a one-year festival and had to cut back once crowds returned to normal. When generative AI arrived, it turned a temporary hiring freeze into a lasting change: managers stopped refilling starter seats and shifted money toward GPUs, data centers, and senior AI or cloud engineers.

\begin{figure}[t]
\centering
\resizebox{\textwidth}{!}{%
\begin{tikzpicture}[x=1cm, y=1cm]
\fill[orange!5] (1.4,0) rectangle (7.4,5.35);
\fill[blue!4] (7.4,0) rectangle (14.8,5.35);

\foreach \lbl/\yy in {0/0.0, 50k/0.825, 100k/1.65, 150k/2.475, 200k/3.30, 250k/4.125, 300k/4.95} {
    \draw[gray!28, thin] (1.4,\yy) -- (14.8,\yy);
    \node[font=\scriptsize, anchor=east] at (1.28,\yy) {\lbl};
}

\draw[black!55, dashed, thick] (7.4,0) -- (7.4,5.35);
\node[font=\footnotesize, color=orange!65!black] at (4.4,5.68) {\textbf{Phase 1: ZIRP \& Overhiring Cut}};
\node[font=\footnotesize, color=blue!55!black] at (11.1,5.68) {\textbf{Phase 2: AI Pivot \& ``AI-Washing''}};

\draw[thick, ->] (1.4,0) -- (15.05,0);
\draw[thick, ->] (1.4,0) -- (1.4,5.42);
\node[rotate=90, font=\footnotesize] at (0.35,2.65) {Reported Tech Layoffs / Job Cuts};

\fill[orange!75!black] (2.15,0) rectangle (3.55,2.727);
\node[font=\scriptsize, align=center, anchor=south] at (2.85,2.78) {\textbf{165.3k}\\(1,065 firms)};
\node[font=\scriptsize, anchor=north] at (2.85,-0.12) {\textbf{2022}};

\fill[red!70!black] (4.85,0) rectangle (6.25,4.384);
\node[font=\scriptsize, align=center, anchor=south] at (5.55,4.44) {\textbf{265.7k}\\(1,194 firms)};
\node[font=\scriptsize, anchor=north] at (5.55,-0.12) {\textbf{2023}};

\fill[blue!60!black] (8.15,0) rectangle (9.55,2.548);
\node[font=\scriptsize, align=center, anchor=south] at (8.85,2.60) {\textbf{154.4k}\\(553 firms)};
\node[font=\scriptsize, anchor=north] at (8.85,-0.12) {\textbf{2024}};

\fill[blue!70!black] (10.55,0) rectangle (11.95,2.023);
\node[font=\scriptsize, align=center, anchor=south] at (11.25,2.08) {\textbf{122.6k}\\(279 firms)};
\node[font=\scriptsize, anchor=north] at (11.25,-0.12) {\textbf{2025 Total}};

\fill[teal!65!black] (12.75,0) rectangle (14.15,0.904);
\node[font=\scriptsize, align=center, anchor=south] at (13.45,0.96) {\textbf{54.8k*}\\(AI-attributed)};
\node[font=\scriptsize, anchor=north, align=center] at (13.45,-0.12) {\textbf{2025 AI Cuts*}};

\node[fill=red!7, draw=red!60!black, rounded corners=2pt, font=\scriptsize, align=center, inner sep=3pt] (cb) at (3.05,4.45) {\textbf{Early 2022:}\\AI-exposed risk rose\\\emph{before} ChatGPT~\cite{frank2026deteriorated}};
\draw[-{Stealth[length=2mm]}, red!70!black, thick] (cb.south) -- (2.85,3.55);

\node[font=\scriptsize, color=black!65, anchor=west] at (1.35,-0.80) {Sources: Layoffs.fyi annual global tech/startup totals (2022--2025); *Challenger, Gray \& Christmas U.S. explicitly AI-attributed cuts in 2025~\cite{layoffsfyi2025}.};
\end{tikzpicture}%
}
\caption{Annual global tech layoffs (2022--2025) showing the post-COVID overhiring correction peaking in 2023 (265.7k) before transitioning toward targeted AI-era restructuring and AI-attributed cuts in 2025.}
\label{fig:layoffs_wave}
\end{figure}
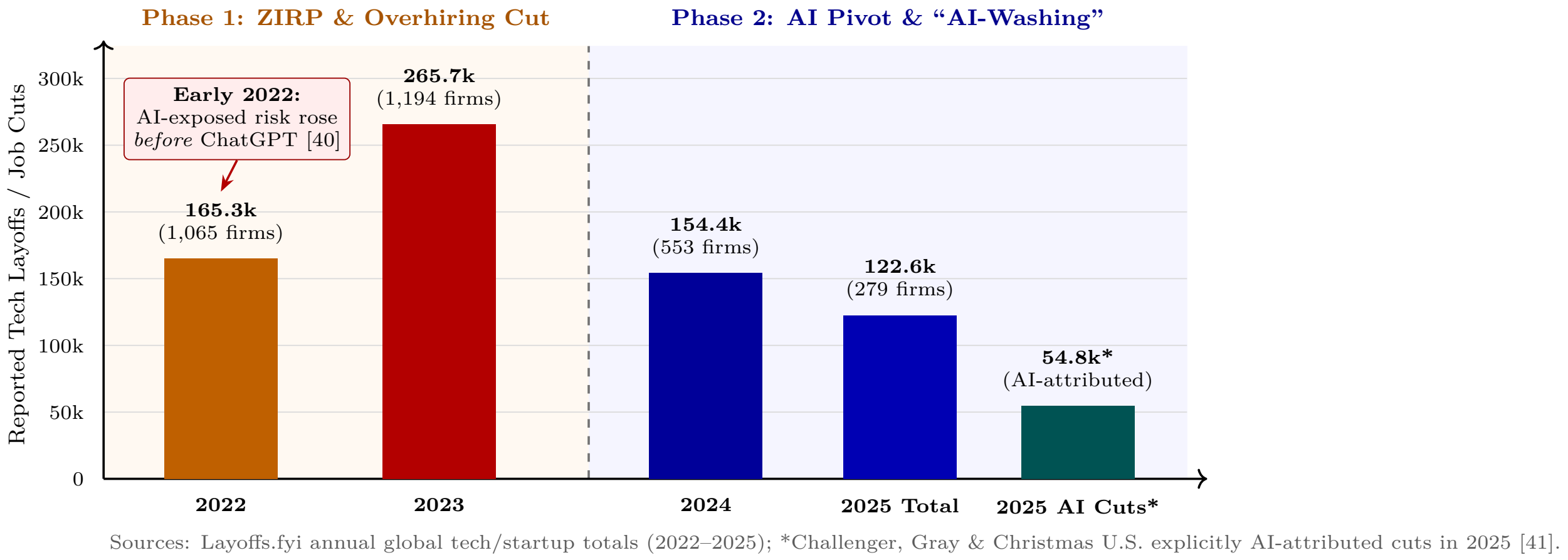

\subsection{Pandemic Overhiring, Interest Rates, and the 2022--2023 Peak}
During 2020--2021 lockdowns, central banks kept interest rates near zero (the ZIRP era) while remote work and online commerce boosted tech revenue. Many large firms doubled headcounts within two years, assuming that jump would keep compounding. When inflation climbed and interest rates rose in early 2022, capital turned expensive overnight. Figure~\ref{fig:layoffs_wave} plots the result using Layoffs.fyi tracking~\cite{layoffsfyi2025}: global tech and startup layoffs jumped to roughly \textbf{165,269} employees across 1,065 companies in 2022 and peaked at \textbf{265,660} across 1,194 companies in 2023, before easing to \textbf{154,422} in 2024 (553 companies) and \textbf{122,606} in 2025 (279 companies). Epidemiological wave modeling by Vale (2023)~\cite{vale2023layoffs} shows how these 2022--2023 cuts spread in synchronized sector waves, while Marjit and Das (2023)~\cite{marjit2023layoffs} model how macro tightening and revenue slowdowns alter the balance between domestic high-cost tech staff and outsourced delivery teams.

\subsection{Evidence That Deterioration Started Before ChatGPT}
The strongest empirical test separating macro timing from ChatGPT comes from Frank, Javadian Sabet, Simon, Bana, and Yu (2026)~\cite{frank2026deteriorated}. Examining U.S. unemployment insurance claims, millions of LinkedIn profiles, and university course syllabi, they show that unemployment risk in AI-exposed occupations began rising in \textbf{early 2022}, months before ChatGPT launched, and that 2021 graduate cohorts already entered AI-exposed roles at lower rates than earlier classes. Just as notable, graduates who took AI-exposed university coursework still earned higher first-job pay and had shorter job searches after ChatGPT arrived. This dovetails with Lambert and Schindler (2026)~\cite{lambert2026broken}, who found that remote-work (WFH) exposure accounts for a large share of the apparent early-career AI dip when analyzed side by side.

\subsection{From Overhiring Cuts to ``AI-Washing'' (2024--2026)}
By 2024--2026, total layoff volume fell below the 2023 peak, yet the corporate story changed sharply. Challenger, Gray \& Christmas recorded \textbf{54,836} explicitly AI-attributed U.S. job cuts in 2025 alone~\cite{layoffsfyi2025}. Still, Forrester Research's \emph{AI Job Impact Forecast, US, 2025--2030} (2026)~\cite{forrester2026aiwashing}, projecting roughly 6\% U.S. job losses (10.4M roles) alongside 20\% augmented by 2030, warns strongly against \textbf{``AI-washing.''} Many firms publicly blamed routine overhiring corrections, slower demand, or margin cuts on AI because equity markets reward efficiency narratives, even when those firms did not yet have mature AI systems ready to replace the cut roles. Forrester notes that over half of employers who rushed into AI-attributed cuts later faced operational bottlenecks and quiet rehiring. In short, post-COVID overhiring and rate hikes \emph{triggered} the 2022--2023 layoff wave; AI amplified the shift by keeping junior hiring tight and steering budgets toward AI infrastructure.

\section{Most Demanding and Ideal IT Careers Right Now (2026) and Undergraduate Readiness}

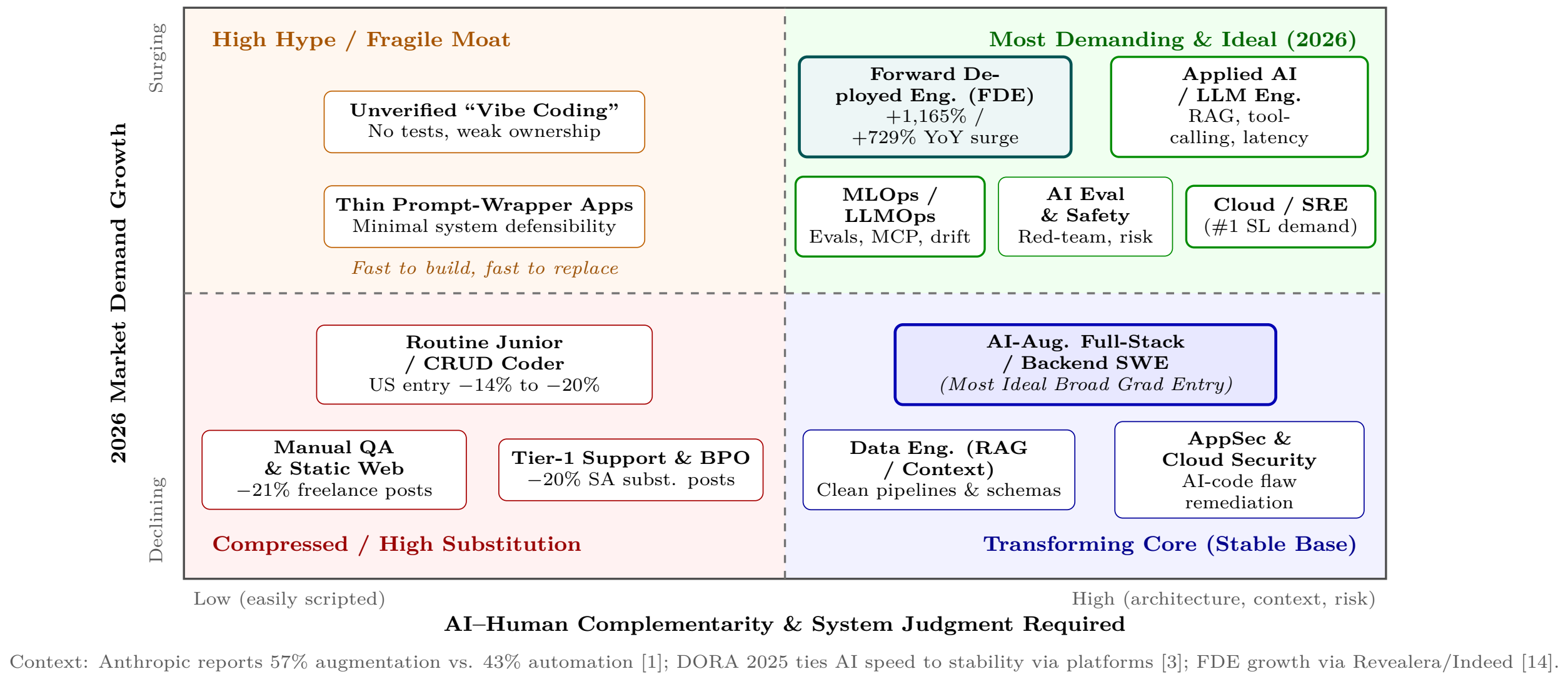
\begin{figure}[t]
\centering
\resizebox{\textwidth}{!}{%
\begin{tikzpicture}[x=1cm, y=1cm,
    pill/.style={rounded corners=3pt, draw=black!65, fill=white, font=\scriptsize, align=center, inner sep=3.8pt, minimum height=0.82cm}
]
\fill[green!6] (9.0,4.4) rectangle (17.0,8.2);
\fill[blue!5] (9.0,0.6) rectangle (17.0,4.4);
\fill[orange!6] (1.0,4.4) rectangle (9.0,8.2);
\fill[red!5] (1.0,0.6) rectangle (9.0,4.4);

\draw[thick, black!70] (1.0,0.6) rectangle (17.0,8.2);
\draw[dashed, black!55, thick] (9.0,0.6) -- (9.0,8.2);
\draw[dashed, black!55, thick] (1.0,4.4) -- (17.0,4.4);

\node[font=\footnotesize, color=green!40!black, anchor=north east] at (16.75,8.02) {\textbf{Most Demanding \& Ideal (2026)}};
\node[font=\footnotesize, color=blue!55!black, anchor=south east] at (16.75,0.78) {\textbf{Transforming Core (Stable Base)}};
\node[font=\footnotesize, color=orange!65!black, anchor=north west] at (1.25,8.02) {\textbf{High Hype / Fragile Moat}};
\node[font=\footnotesize, color=red!60!black, anchor=south west] at (1.25,0.78) {\textbf{Compressed / High Substitution}};

\node[font=\footnotesize] at (9.0,-0.02) {\textbf{AI--Human Complementarity \& System Judgment Required}};
\node[font=\scriptsize, color=black!65, anchor=west] at (1.0,0.32) {Low (easily scripted)};
\node[font=\scriptsize, color=black!65, anchor=east] at (17.0,0.32) {High (architecture, context, risk)};

\node[rotate=90, font=\footnotesize] at (0.12,4.4) {\textbf{2026 Market Demand Growth}};
\node[rotate=90, font=\scriptsize, color=black!65, anchor=west] at (0.65,0.68) {Declining};
\node[rotate=90, font=\scriptsize, color=black!65, anchor=east] at (0.65,8.12) {Surging};

\node[pill, draw=teal!65!black, line width=1.1pt, fill=teal!7, text width=3.35cm] at (11.0,6.88) {\textbf{Forward Deployed Eng. (FDE)}\\+1,165\% / +729\% YoY surge};
\node[pill, draw=green!55!black, thick, text width=3.15cm] at (15.05,6.88) {\textbf{Applied AI / LLM Eng.}\\RAG, tool-calling, latency};

\node[pill, draw=green!55!black, thick, text width=2.25cm] at (10.40,5.42) {\textbf{MLOps / LLMOps}\\Evals, MCP, drift};
\node[pill, draw=green!55!black, text width=2.05cm] at (13.00,5.42) {\textbf{AI Eval \& Safety}\\Red-team, risk};
\node[pill, draw=green!55!black, thick, text width=2.25cm] at (15.60,5.42) {\textbf{Cloud / SRE}\\(\#1 SL demand)};

\node[pill, draw=blue!70!black, line width=1.1pt, fill=blue!9, text width=4.8cm] at (13.0,3.45) {\textbf{AI-Aug. Full-Stack / Backend SWE}\\\emph{(Most Ideal Broad Grad Entry)}};
\node[pill, draw=blue!60!black, text width=3.35cm] at (11.05,2.05) {\textbf{Data Eng. (RAG / Context)}\\Clean pipelines \& schemas};
\node[pill, draw=blue!60!black, text width=3.05cm] at (15.05,2.05) {\textbf{AppSec \& Cloud Security}\\AI-code flaw remediation};

\node[pill, draw=orange!75!black, text width=4.0cm] at (5.0,6.68) {\textbf{Unverified ``Vibe Coding''}\\No tests, weak ownership};
\node[pill, draw=orange!75!black, text width=4.0cm] at (5.0,5.42) {\textbf{Thin Prompt-Wrapper Apps}\\Minimal system defensibility};
\node[font=\scriptsize, color=orange!60!black, align=center] at (5.0,4.72) {\emph{Fast to build, fast to replace}};

\node[pill, draw=red!65!black, text width=4.2cm] at (5.0,3.45) {\textbf{Routine Junior / CRUD Coder}\\US entry $-$14\% to $-$20\%};
\node[pill, draw=red!65!black, text width=3.25cm] at (3.0,2.05) {\textbf{Manual QA \& Static Web}\\$-$21\% freelance posts};
\node[pill, draw=red!65!black, text width=3.25cm] at (6.95,2.05) {\textbf{Tier-1 Support \& BPO}\\$-$20\% SA subst. posts};

\node[font=\scriptsize, color=black!65, align=center] at (9.0,-0.52) {Context: Anthropic reports 57\% augmentation vs. 43\% automation~\cite{handa2025anthropic}; DORA 2025 ties AI speed to stability via platforms~\cite{dora2025ai}; FDE growth via Revealera/Indeed~\cite{chiu2025fde}.};
\end{tikzpicture}%
}
\caption{2026 IT career positioning quadrant comparing market demand growth against AI--human complementarity, highlighting Forward Deployed Engineering (FDE) alongside specialist AI/platform tracks and the ideal broad entry path for graduates.}
\label{fig:career_matrix}
\end{figure}

Job-posting research shows that AI reshapes work at the task-bundle level faster than it erases entire job titles~\cite{khukhunaishvili2026skill,rinz2026labor,frank2026exposed}. To give students and employers a clear picture, Fig.~\ref{fig:career_matrix} maps major IT roles by 2026 demand growth and AI--human complementarity, adding \textbf{Forward Deployed Engineering (FDE)} alongside specialist AI and platform roles.

\subsection{Most Demanding Careers Right Now (Including Forward Deployed Engineering)}
Combining WEF \emph{Future of Jobs 2025}~\cite{wef2025jobs} with practitioner MLOps, LLM, and job-market tracking studies~\cite{stone2025mlops,mailach2025llmprod,robbes2026agentic,chiu2025fde} highlights five clusters with the highest hiring pull right now:
\begin{itemize}
    \item \textbf{Forward Deployed Engineer (FDE / FDSE):} Pioneered by Palantir and expanded rapidly by OpenAI, Anthropic, AWS, Microsoft, and Stripe, FDEs embed directly with enterprise clients to integrate AI models into messy legacy databases, strict security walls, and real business workflows. Analyzing $\sim$1,000 postings via Revealera and Bloomberry, Chiu (2026)~\cite{chiu2025fde} reports \textbf{+1,165\% YoY growth} (Jan--Oct 2025 vs. Jan--Oct 2024, banking/finance leading at 24\%), while Indeed data showed \textbf{+729\% YoY growth} in April 2026 (+5,230\% over January 2025 baseline).
    \item \textbf{Applied AI / LLM Engineer:} Builds production RAG, structured tool-calling, fine-tuning, latency tuning, and token-cost controls around company data~\cite{mailach2025llmprod,worldbank2025jobs}.
    \item \textbf{MLOps / LLMOps and Agentic Systems Architect:} Runs prompt versioning, automated regression evaluations, drift monitoring, and multi-agent tool pipelines (e.g., MCP)~\cite{stone2025mlops,robbes2026agentic}.
    \item \textbf{Cloud, SRE, and AI Platform Engineer:} Amarasooriya (2024)~\cite{amarasooriya2024ict} flags cloud engineering as Sri Lanka's \#1 graduate demand area, and Google DORA (2025)~\cite{dora2025ai} confirms internal platforms are what keep AI-accelerated delivery stable.
    \item \textbf{AI Security, Evaluation, and Governance Specialist:} Addresses rising composite static-analysis warnings (+30.26\% under Cursor, spanning reliability, maintainability, and security~\cite{he2026cursor}), adversarial testing, and banking or telco compliance. Posting analyses caution that narrower titles like ``AI evaluator'' often grow faster as embedded skill bundles inside software and ML jobs than as standalone titles~\cite{khukhunaishvili2026skill,rinz2026labor}.
\end{itemize}

\subsection{Most Ideal Career Entry Path for Graduates}
Peak percentage growth does not automatically equal the easiest first job. Specialist FDE, LLMOps, or Agentic Architect roles usually expect prior production judgment. For an undergraduate entering the market in 2026, the \textbf{most ideal broad career path} is \textbf{AI-Augmented Full-Stack/Backend + Cloud Systems Engineering}: strong typing, API contracts, automated testing, database design, CI/CD, and cloud deployment. That track stays valuable even if specific LLM frameworks turn over, and it gives graduates the cleanest step into FDE, Applied AI, LLMOps, or AppSec within two to three years. By contrast, relying solely on boilerplate CRUD, manual QA scripting, static websites, or Tier-1 support exposes graduates directly to the compressed bottom-left quadrant of Fig.~\ref{fig:career_matrix}. Table~\ref{tab:roles} tracks each role across all three eras.

\begin{table}[t]
\centering
\caption{Chronological IT Role Evolution Across Three Eras and 2026 Career Fit}
\label{tab:roles}
\resizebox{\textwidth}{!}{%
\footnotesize
\setlength{\tabcolsep}{4pt}
\begin{tabular}{@{}>{\raggedright\arraybackslash}p{2.9cm}>{\raggedright\arraybackslash}p{2.3cm}>{\raggedright\arraybackslash}p{2.6cm}>{\raggedright\arraybackslash}p{2.8cm}>{\raggedright\arraybackslash}p{2.3cm}>{\raggedright\arraybackslash}p{3.4cm}@{}}
\toprule
\textbf{Role / Track} & \textbf{Before Nov 2022} & \textbf{After (2023--24)} & \textbf{Current (2025--26)} & \textbf{2026 Status / Fit} & \textbf{Key Evidence} \\
\midrule
Entry-Level / Routine Junior SWE & High-volume paid training entry & Boilerplate speedups begin & Starter tickets automated; higher bar & \textbf{Compressed} (Avoid alone) & Westby~\cite{westby2026entry} ($-$14--15\%); ADP~\cite{brynjolfsson2026canaries} ($-$19--20\%); Meng~\cite{meng2026young} \\
Manual QA \& Static Web Dev & Steady hiring \& gig volume & Templates \& scripts automated & Pivots to test automation & \textbf{Declining} (Upgrade) & WEF~\cite{wef2025jobs}; Demirci~\cite{demirci2025freelance} ($-$21\% freelance) \\
Tier-1 Support \& Basic BPO & Large South Asia entry base & Chatbots absorb scripted tickets & Routine listings drop sharply & \textbf{Declining} (High risk) & Brynjolfsson~\cite{brynjolfsson2025work} (+15\%); World Bank~\cite{worldbank2025jobs} ($-$20\% SA) \\
\midrule
Full-Stack / Backend SWE & Syntax-heavy feature coding & Copilot pair-coding rises & System \& diff orchestration; typing & \textbf{Ideal Grad Entry} & Robbes~\cite{robbes2026agentic} (22--29\%); Octoverse~\cite{github2025octoverse} (TS \#1) \\
Cloud / SRE / Platform Eng. & Core CI/CD \& infra demand & Cloud cost \& AI API ops & Platform backbone for AI stability & \textbf{Most Demanding} (\#1 SL) & Amarasooriya~\cite{amarasooriya2024ict}; DORA 2025~\cite{dora2025ai} \\
Data Eng. \& AppSec & ETL pipelines; manual audits & AI data prep \& SAST tools & RAG context + AI-flaw fixes & \textbf{Transforming} (Strong) & He et al.~\cite{he2026cursor} (+30.26\% comp. warn.); WEF~\cite{wef2025jobs} \\
\midrule
Forward Deployed Eng. (FDE) & Niche model (Palantir-style) & Early AI vendor pilot teams & Client-embedded prod AI integration & \textbf{Fastest \% Surge} (Niche) & Chiu~\cite{chiu2025fde} (+1,165\% / +729\% YoY) \\
Applied AI / LLM Engineer & Niche ML research teams & Early prompt \& API pilots & Prod RAG, fine-tuning, cost tuning & \textbf{Peak Demand} (Specialist) & World Bank~\cite{worldbank2025jobs} (7.3\% SL ads); Mailach~\cite{mailach2025llmprod} \\
MLOps / LLMOps \& Agentic & Traditional MLOps only & Prompt/eval tooling emerges & MCP agents, drift \& eval harnesses & \textbf{Peak Demand} (Senior-lean) & Stone~\cite{stone2025mlops}; Robbes~\cite{robbes2026agentic} (31 vs. 11 lines) \\
AI Eval, Safety \& Gov. & Minimal standalone demand & Policy drafts \& red-teaming & Regulated banking/telco guardrails & \textbf{Rising Bundle} (Embedded) & Khukhunaishvili~\cite{khukhunaishvili2026skill}; Rinz~\cite{rinz2026labor} \\
\bottomrule
\end{tabular}%
}
\end{table}

\subsection{Four-Year Undergraduate Roadmap and Sri Lanka Positioning}
Education research sends a clear warning about passive AI copying. In their 23-study meta-analysis, Maier et al. (2026)~\cite{maier2026meta} found no significant overall learning gain ($g = 0.14$) and a \textbf{non-significant exam effect ($g = -0.06$, $p = 0.674$)} when AI tools were removed, compared with $+0.76$ when AI stayed allowed during testing. Relying on ChatGPT to finish every early lab works like learning to drive with turn-by-turn GPS turned on from day one: students reach the destination fast, yet they get lost the moment the signal drops in an exam or live outage. Denny et al. (2024)~\cite{denny2024computing} and Yu and Moon (2026)~\cite{yu2026nextsenior} warn that skipping early struggle damages the path that turns juniors into seniors, a risk visible in UCSC's 94.9\% assessed-task LLM use~\cite{weerasinghe2026llm} and critical-thinking concerns~\cite{ranatunga2025cognitive}. Table~\ref{tab:undergrad} contrasts durable skills against weak bets.

\begin{table}[t]
\centering
\caption{High-Value Competencies vs. Weak Bets for CS/IT Undergraduates (Global \& Sri Lanka)}
\label{tab:undergrad}
\resizebox{\textwidth}{!}{%
\footnotesize
\setlength{\tabcolsep}{4pt}
\begin{tabular}{@{}>{\raggedright\arraybackslash}p{4.6cm}>{\raggedright\arraybackslash}p{4.4cm}>{\raggedright\arraybackslash}p{7.4cm}@{}}
\toprule
\textbf{Prioritize Deeply (Durable Skill)} & \textbf{Do Not Rely On Alone} & \textbf{Empirical Basis} \\
\midrule
System architecture \& distributed systems & Memorizing syntax or boilerplate & LLMs handle isolated snippets well, not multi-service trade-offs~\cite{becker2025metr,weerasinghe2026llm} \\
Debugging, PR review \& automated tests & Copy-pasting AI code unchecked & Cursor adds +30.3\% composite warnings \& +41.6\% complexity~\cite{he2026cursor}; 54.78\% verify manually~\cite{weerasinghe2026llm} \\
Strong typing, API contracts \& AppSec & Unstructured ``vibe coding'' & TypeScript catches LLM mistakes~\cite{github2025octoverse}; composite static-analysis warnings (+30.3\%) rise post-AI~\cite{he2026cursor} \\
Cloud, DevOps, MLOps \& LLM evals & Tutorial CRUD clones only & Cloud is \#1 SL demand~\cite{amarasooriya2024ict}; DORA needs strong platforms~\cite{dora2025ai,stone2025mlops,mailach2025llmprod} \\
Client scoping, domain \& communication & Narrow ticket execution only & FDE surge~\cite{chiu2025fde}; entry ads ask for problem-solving~\cite{westby2026entry} \\
AI-off core labs (Socratic tutor use) & Finishing every lab with ChatGPT & Addresses null AI-off exam effect ($g{=}{-}0.06$, n.s.)~\cite{maier2026meta} \& $-12.5\%$ ownership loss~\cite{martinlopez2026understanding} \\
\bottomrule
\end{tabular}%
}
\end{table}

\begin{itemize}
    \item \textbf{Years 1--2 (Build Core Foundations AI-Off):} Learn data structures, algorithms, operating systems, databases, and networking with code generation turned off first. Use LLMs mainly for line-by-line explanations, matching the 71.97\% (113/157) of UCSC undergraduates who asked for line-by-line explanations of complex AI code (Weerasinghe et al., 2026~\cite{weerasinghe2026llm}). Pick up typed languages (TypeScript, typed Python), Git, and unit testing early.
    \item \textbf{Year 3 (Meet the Day-One Bar):} Replace tutorial clones with 1--2 deployed systems featuring Docker, CI/CD, cloud hosting, monitoring, authentication/security checks, and automated tests. Submit pull requests to mature open-source projects to build codebase-reading skill~\cite{becker2025metr,robbes2026agentic}.
    \item \textbf{Year 4 (Add Measured AI Depth):} Build one \emph{evaluated} AI system (a RAG or multi-agent workflow with regression tests, latency and token-cost tracking, and safety guardrails) to show real LLMOps readiness~\cite{stone2025mlops,mailach2025llmprod}.
    \item \textbf{Sri Lanka Strategic Positioning:} Graduates stand strongest targeting three tracks: (1)~Colombo enterprise AI integration in banking, telco, and regulated sectors; (2)~high-trust remote global engineering backed by architecture skill and clear English technical writing; or (3)~MSc/research paths supported by public open-source and capstone work.
\end{itemize}

\section{Potential New Career Paths for Current Software Engineers and Comparative Trend Analysis}

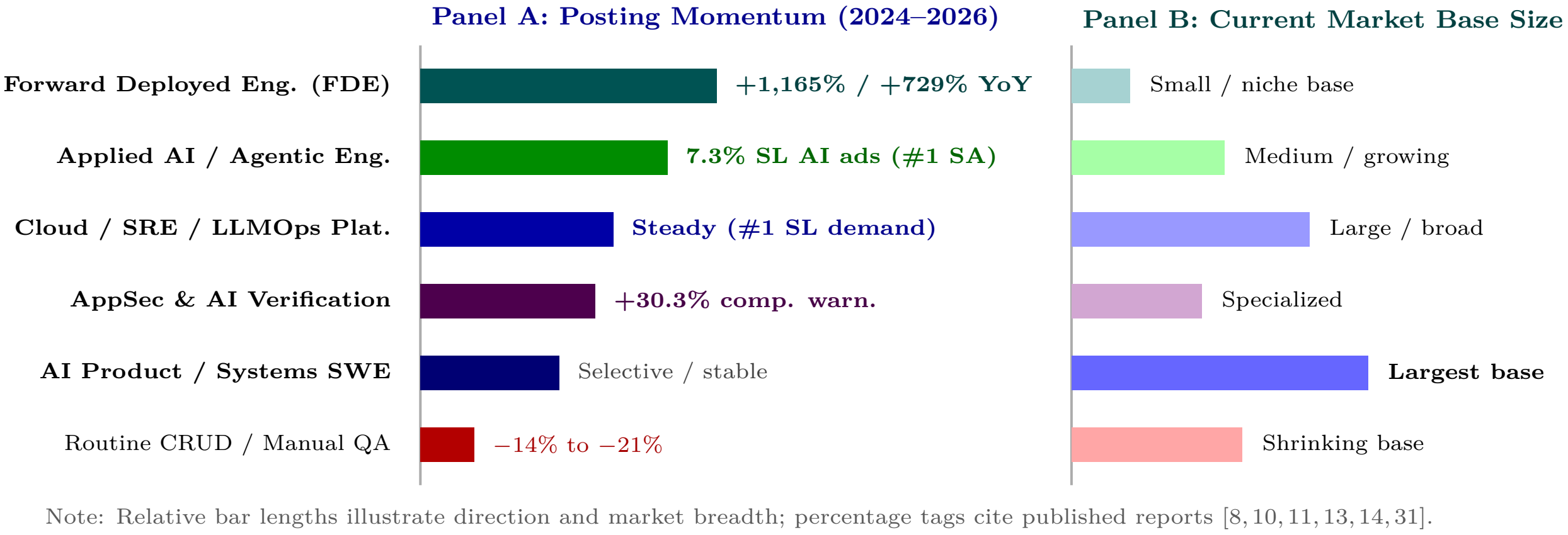
\begin{figure}[t]
\centering
\resizebox{\textwidth}{!}{%
\begin{tikzpicture}[x=1cm, y=1cm]
\node[font=\footnotesize, color=blue!55!black, anchor=west] at (4.9,5.55) {\textbf{Panel A: Posting Momentum (2024--2026)}};
\node[font=\footnotesize, color=teal!50!black, anchor=west] at (12.15,5.55) {\textbf{Panel B: Current Market Base Size}};

\draw[gray!65, thick] (4.9,0.35) -- (4.9,5.25);
\draw[gray!65, thick] (12.15,0.35) -- (12.15,5.25);

\node[font=\scriptsize, anchor=east] at (4.7,4.8) {\textbf{Forward Deployed Eng. (FDE)}};
\fill[teal!65!black] (4.9,4.61) rectangle (8.20,4.99);
\node[font=\scriptsize, anchor=west, color=teal!50!black] at (8.28,4.8) {\textbf{+1,165\% / +729\% YoY}};
\fill[teal!35] (12.15,4.61) rectangle (12.80,4.99);
\node[font=\scriptsize, anchor=west] at (12.90,4.8) {Small / niche base};

\node[font=\scriptsize, anchor=east] at (4.7,4.0) {\textbf{Applied AI / Agentic Eng.}};
\fill[green!55!black] (4.9,3.81) rectangle (7.65,4.19);
\node[font=\scriptsize, anchor=west, color=green!40!black] at (7.73,4.0) {\textbf{7.3\% SL AI ads (\#1 SA)}};
\fill[green!35] (12.15,3.81) rectangle (13.85,4.19);
\node[font=\scriptsize, anchor=west] at (13.95,4.0) {Medium / growing};

\node[font=\scriptsize, anchor=east] at (4.7,3.2) {\textbf{Cloud / SRE / LLMOps Plat.}};
\fill[blue!65!black] (4.9,3.01) rectangle (7.05,3.39);
\node[font=\scriptsize, anchor=west, color=blue!55!black] at (7.13,3.2) {\textbf{Steady (\#1 SL demand)}};
\fill[blue!40] (12.15,3.01) rectangle (14.80,3.39);
\node[font=\scriptsize, anchor=west] at (14.90,3.2) {Large / broad};

\node[font=\scriptsize, anchor=east] at (4.7,2.4) {\textbf{AppSec \& AI Verification}};
\fill[violet!60!black] (4.9,2.21) rectangle (6.85,2.59);
\node[font=\scriptsize, anchor=west, color=violet!55!black] at (6.93,2.4) {\textbf{+30.3\% comp. warn.}};
\fill[violet!35] (12.15,2.21) rectangle (13.60,2.59);
\node[font=\scriptsize, anchor=west] at (13.70,2.4) {Specialized};

\node[font=\scriptsize, anchor=east] at (4.7,1.6) {\textbf{AI Product / Systems SWE}};
\fill[blue!45!black] (4.9,1.41) rectangle (6.45,1.79);
\node[font=\scriptsize, anchor=west, color=black!75] at (6.53,1.6) {Selective / stable};
\fill[blue!60] (12.15,1.41) rectangle (15.45,1.79);
\node[font=\scriptsize, anchor=west] at (15.55,1.6) {\textbf{Largest base}};

\node[font=\scriptsize, anchor=east] at (4.7,0.8) {Routine CRUD / Manual QA};
\fill[red!70!black] (4.9,0.61) rectangle (5.50,0.99);
\node[font=\scriptsize, anchor=west, color=red!65!black] at (5.58,0.8) {$-$14\% to $-$21\%};
\fill[red!35] (12.15,0.61) rectangle (14.05,0.99);
\node[font=\scriptsize, anchor=west] at (14.15,0.8) {Shrinking base};

\node[font=\scriptsize, color=black!65, anchor=west] at (0.6,-0.02) {Note: Relative bar lengths illustrate direction and market breadth; percentage tags cite published reports~\cite{chiu2025fde,worldbank2025jobs,amarasooriya2024ict,he2026cursor,westby2026entry,demirci2025freelance}.};
\end{tikzpicture}%
}
\caption{Comparative trend and market-size snapshot for working software engineers evaluating 2026 career pivots: Forward Deployed Engineering shows the fastest percentage growth from a small niche base, while Cloud/SRE Platform and AI-First Product/Systems SWE anchor the largest hiring pools.}
\label{fig:swe_trends}
\end{figure}

Working software engineers already hold an advantage over new entrants: they understand production incidents, legacy trade-offs, and team code review~\cite{daniotti2026diffusion}. The practical question in 2026 is \emph{which adjacent specialization} pairs best with existing experience. Figure~\ref{fig:swe_trends} separates \textbf{percentage posting momentum} from \textbf{total market base size} so engineers do not confuse an explosive niche title with a broad enterprise job pool.

Table~\ref{tab:swe_pivots} compares five practical transition tracks side by side for current software engineers:
\begin{enumerate}
    \item \textbf{Forward Deployed Engineer (FDE):} Best suited to full-stack or backend engineers who enjoy talking directly with customers, untangling legacy enterprise data, and shipping under real deadlines~\cite{chiu2025fde}.
    \item \textbf{Applied AI / Agentic Systems Engineer:} Roughly 80\% solid software engineering (APIs, state, latency, cost, and automated evaluation suites) and 20\% LLM mechanics~\cite{mailach2025llmprod,robbes2026agentic}.
    \item \textbf{AI-First Product Engineer:} The natural upgrade for full-stack generalists: owning product metrics, UX feedback loops, strict typing, and test suites while letting coding agents handle repetitive scaffolding~\cite{github2025octoverse,westby2026entry}.
    \item \textbf{Cloud, SRE, and LLMOps Platform Engineer:} Ideal for backend and DevOps engineers moving into inference reliability, sandboxed agent pipelines, and drift monitoring~\cite{amarasooriya2024ict,dora2025ai,stone2025mlops}.
    \item \textbf{AppSec, AI Verification, and Governance Engineer:} Strong fit for engineers focused on testing, code quality, security audits, and regulated deployments where AI-generated flaws create real liability~\cite{he2026cursor,khukhunaishvili2026skill}.
\end{enumerate}

\begin{table}[t]
\centering
\caption{Five Practical Career Pivot Paths for Working Software Engineers Compared with Core SWE (2026)}
\label{tab:swe_pivots}
\resizebox{\textwidth}{!}{%
\footnotesize
\setlength{\tabcolsep}{4pt}
\begin{tabular}{@{}>{\raggedright\arraybackslash}p{3.0cm}>{\raggedright\arraybackslash}p{2.9cm}>{\raggedright\arraybackslash}p{3.7cm}>{\raggedright\arraybackslash}p{2.2cm}>{\raggedright\arraybackslash}p{4.3cm}@{}}
\toprule
\textbf{Transition Track} & \textbf{2024--2026 Trend vs. Core SWE} & \textbf{Key Skill Bridge from Current SWE} & \textbf{AI Substitution Risk} & \textbf{Global \& Sri Lanka Fit} \\
\midrule
Forward Deployed Eng. (FDE) & Explosive \% surge (+729\%--1,165\% YoY~\cite{chiu2025fde}); small base & Full-stack + RAG/data plumbing + client scoping & Very Low (embedded context) & High global vendor/bank demand; growing Colombo consulting fit \\
Applied AI / Agentic Systems & Steep growth vs. flat core SWE (7.3\% SL AI ads~\cite{worldbank2025jobs}) & Tool-calling, eval harnesses, token cost, retries & Low (reliability-bound) & Strong globally \& in SL enterprise banking/telco teams \\
AI-First Product Engineer & Stable/selective; largest overall job pool & End-to-end UX, product metrics, typing, agentic PRs & Low--Moderate & Broadest fit across startups, SaaS, and remote roles \\
Cloud / SRE / LLMOps Platform & Steady expansion; DORA stability anchor~\cite{dora2025ai} & Docker/K8s, IaC, CI/CD, observability, model ops & Very Low (ops-critical) & \#1 Sri Lankan employer demand~\cite{amarasooriya2024ict}; strong global demand \\
AppSec \& AI Verification & Rising with AI-era quality risk (+30.3\% warnings~\cite{he2026cursor}) & SAST/DAST, red-teaming, policy \& PR security gates & Very Low (audit/trust) & Strong in regulated finance, healthcare \& export compliance \\
\bottomrule
\end{tabular}%
}
\end{table}

\begin{figure}[t]
\centering
\resizebox{\textwidth}{!}{%
\begin{tikzpicture}[
    node distance=0.35cm and 0.45cm,
    solved/.style={draw=blue!70!black, rounded corners=3pt, fill=blue!4, text width=4.8cm, minimum height=0.98cm, align=center, font=\footnotesize},
    risk/.style={draw=orange!80!black, rounded corners=3pt, fill=orange!6, text width=4.8cm, minimum height=0.98cm, align=center, font=\footnotesize},
    gap/.style={draw=green!55!black, rounded corners=3pt, fill=green!5, text width=5.4cm, minimum height=0.98cm, align=center, font=\footnotesize},
    arr/.style={-{Stealth[length=2mm]}, thick, draw=black!70}
]
\node[solved] (s1) {\textbf{Bounded AI Speedups}\\+21\% to +56\% RCTs; 90\% DORA use};
\node[risk, right=of s1] (r1) {\textbf{Debt \& Lower Stability}\\+41.6\% comp.; $-$12.5\% own.; DORA drop};
\node[gap, right=of r1] (g1) {\textbf{Gap 3: Agentic Governance}\\PR-level quality \& security gates};

\node[solved, below=of s1] (s2) {\textbf{Overhiring + Entry Automation}\\266k 2023 cuts + 43\% automation};
\node[risk, right=of s2] (r2) {\textbf{AI-Washing \& Junior Squeeze}\\55k AI cuts; $-$14--20\% entry; $g{=}{-}0.06$ n.s.};
\node[gap, right=of r2] (g2) {\textbf{Gaps 2 \& 5: Career \& Learning}\\Apprenticeship \& AI-off lab RCTs};

\node[solved, below=of s2] (s3) {\textbf{High Sri Lanka AI Adoption}\\7.3\% AI ads; \#2 ChatGPT/capita};
\node[risk, right=of s3] (r3) {\textbf{Low Compl. \& Brain Drain}\\Lowest SA compl. + 2022 departures};
\node[gap, right=of r3] (g3) {\textbf{Gaps 1 \& 4: SL Micro-Evidence}\\Causal DiD panels \& IT-BPM index};

\draw[arr] (s1) -- (r1); \draw[arr] (r1) -- (g1);
\draw[arr] (s2) -- (r2); \draw[arr] (r2) -- (g2);
\draw[arr] (s3) -- (r3); \draw[arr] (r3) -- (g3);
\end{tikzpicture}%
}
\caption{Shift-to-risk-to-gap mapping showing how post-COVID macro corrections and post-ChatGPT AI gains created new quality, career, and regional risks that define the five open empirical research gaps.}
\label{fig:bottlenecks}
\end{figure}
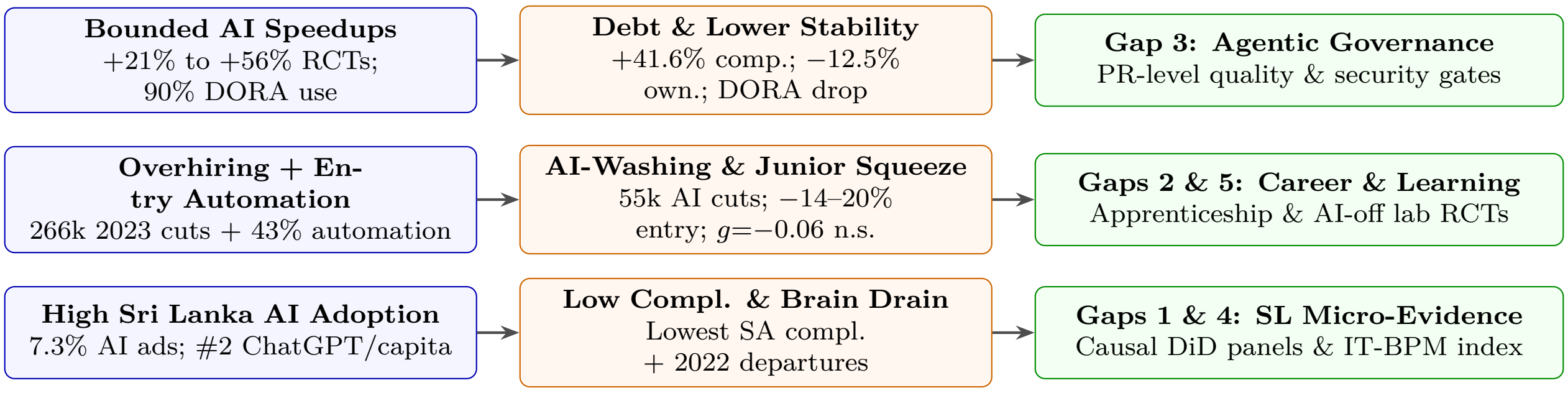

\section{Comparative Synthesis and Open Research Gaps}

Figure~\ref{fig:bottlenecks} links each shift directly to the problem it created and the open research gap left behind. Full 7-column matrices across 36 core papers and reports appear in Tables~\ref{tab:synth1} and~\ref{tab:synth2} of the Appendix.

\subsection{Established Empirical Facts vs. Speculative Claims}
\begin{itemize}
    \item \textbf{Established Facts:} Controlled speedups (21\%--55.8\%, +26.08\% corporate tasks), lab-to-field drop-off ($g{=}0.73 \rightarrow 0.19$ ent. / $0.01$ OSS, n.s.), mature-repo METR slowdown (+19\%), Cursor debt (+30.26\% composite warnings, +41.64\% complexity), DORA's 90\% adoption alongside lower stability, Anthropic's 57\%/43\% split and below-ceiling observed exposure, OpenAI/Harvard's 10\% adult reach and 4.2\% consumer chat programming share, early-2022 pre-ChatGPT deterioration~\cite{frank2026deteriorated}, 2022--2025 layoff waves (165k, 266k, 154k, 123k)~\cite{layoffsfyi2025}, FDE posting growth (+1,165\% Revealera / +729\% Indeed YoY)~\cite{chiu2025fde}, U.S. entry compression (14\%--20\%), Nordic nulls, Sri Lanka's 7.3\% AI posting share, 2022 migration losses (311,056 departures), and local verification rates (54.78\%) are all backed by measured data.
    \item \textbf{Speculative Claims:} Predictions that senior software engineering will soon vanish end-to-end, that coding agents will cause permanent global mass unemployment, or that South Asian outsourcing wages will automatically match Western hubs remain unproven until 2027--2030 longitudinal panels arrive.
\end{itemize}

\subsection{How Macro Corrections and Automation Combined}
\begin{itemize}
    \item \textbf{Overhiring Hangover + Starter Automation $\rightarrow$ Thinner Entry Pipeline:} ZIRP corrections triggered 2022--2023 layoffs~\cite{layoffsfyi2025,frank2026deteriorated}; starter-task automation then kept junior intake suppressed~\cite{westby2026entry,hosseini2025seniority}, risking a future shortage of senior architects~\cite{yu2026nextsenior}.
    \item \textbf{High Code Speed $\rightarrow$ Review and Debt Backlog:} Shipping 2.8$\times$ more median added lines~\cite{robbes2026agentic} without matching review gates drives up warnings, complexity~\cite{he2026cursor}, instability~\cite{dora2025ai}, and lower ownership~\cite{martinlopez2026understanding}.
    \item \textbf{High Exposure + Migration $\rightarrow$ Sri Lanka's Complementarity Gap:} Losing experienced mentors in the 2022 crisis~\cite{kaluarachchi2024brain} right when AI gains concentrate among experienced engineers~\cite{daniotti2026diffusion} and students still verify code manually~\cite{weerasinghe2026llm} widens Sri Lanka's complementarity shortfall~\cite{worldbank2025jobs}.
\end{itemize}

\subsection{Five Open Research Gaps}
\begin{enumerate}
    \item \textbf{Causal Labor Panels for Sri Lanka's IT-BPM Sector:} Joint SLASSCOM, ICTA, and job-portal event-study DiD panels separating the 2022 crisis and migration shock from post-ChatGPT AI exposure.
    \item \textbf{Rebuilding the Junior-to-Senior Ladder:} Multi-year cohorts testing structured AI-assisted review gates against unrestricted copilot workflows~\cite{yu2026nextsenior}.
    \item \textbf{Agentic Code Quality and PR Gates:} Benchmarks tracking defect survival, security flaws, and review latency on coding-agent pull requests~\cite{he2026cursor,robbes2026agentic,dora2025ai}.
    \item \textbf{South Asian Offshoring Complementarity Index:} Task-level scoring comparing billable-hour CRUD delivery with architecture and FDE/AI-integration work~\cite{worldbank2025jobs,kandewatta2026exports,chiu2025fde}.
    \item \textbf{AI-Off Retention Trials in Computing Education:} Semester-long RCTs testing oral code defenses, AI-free labs, and Socratic tutoring against open LLM use~\cite{maier2026meta,weerasinghe2026llm}.
\end{enumerate}

\section{Conclusion}
Four years after ChatGPT launched, 51 academic, administrative, repository, macro-layoff, and frontier-lab sources show that AI is changing \emph{how} software work gets done and \emph{who} passes the entry bar much faster than it is shrinking total software employment. Post-COVID overhiring and rising interest rates started the 2022--2023 layoff peak before ChatGPT existed, while AI later fueled capital reallocation, ``AI-washing,'' and sustained junior hiring pressure alongside repository debt and delivery-stability risk. Sri Lanka balances South Asia's highest AI-skill posting share (7.3\%) against its lowest complementarity and post-2022 migration losses. For undergraduates, the clearest plan is keeping CS fundamentals sharp with AI turned off, mastering verification and cloud systems, and adding measured AI skills. For working software engineers, the strongest growth paths combine core engineering judgment with Forward Deployed Engineering, Applied AI/Agentic Systems, Cloud/LLMOps platforms, AI-First Product Engineering, or AppSec verification.

\section*{Declarations}
\begin{itemize}
    \item \textbf{Funding:} The author declares that no funds, grants, or other support were received during the preparation of this manuscript.
    \item \textbf{Competing Interests:} The author has no relevant financial or non-financial interests to disclose.
    \item \textbf{Author Contributions:} Saadh Jawwadh conceived the review, curated and analyzed the literature, ran provenance verification, built all figures and tables, and wrote the manuscript.
    \item \textbf{Ethics Approval:} Not applicable. This article is a literature review and does not involve human participants or animal subjects.
    \item \textbf{Data Availability:} All 77 provenance-verified extraction records, BibTeX sources, and download manifests are archived locally in the companion dataset (\texttt{curated\_dataset.json}) and Zotero collection \texttt{E9V53K9V}, with primary sources listed in Tables~\ref{tab:synth1} and~\ref{tab:synth2}.
\end{itemize}

\bibliographystyle{unsrt}
\bibliography{references}

\clearpage
\appendix
\section{Comparative Synthesis Tables}
\label{app:matrix}
This appendix gathers the 7-column synthesis matrix across 36 core papers and reports (Tables~\ref{tab:synth1} and~\ref{tab:synth2}); academic entries are cataloged in Zotero collection \texttt{E9V53K9V}.

\begin{center}
\vspace{4pt}
\scriptsize
\setlength{\tabcolsep}{3pt}
\captionof{table}{7-Column Synthesis Matrix: Productivity, Lab Reports, Layoffs \& Global Labor (Matrix Rows 1--18)}
\label{tab:synth1}
\resizebox{\textwidth}{!}{%
\begin{tabular}{@{}>{\raggedright\arraybackslash}p{2.35cm}>{\raggedright\arraybackslash}p{2.1cm}>{\raggedright\arraybackslash}p{2.55cm}>{\raggedright\arraybackslash}p{2.4cm}>{\raggedright\arraybackslash}p{2.15cm}>{\raggedright\arraybackslash}p{2.2cm}>{\raggedright\arraybackslash}p{2.25cm}@{}}
\toprule
\textbf{Paper / Report} & \textbf{Limitations} & \textbf{Key Findings} & \textbf{Core Contributions} & \textbf{Datasets} & \textbf{Code / Artifacts} & \textbf{Future Gaps} \\
\midrule
Peng et al. (2023)~\cite{peng2023copilot} & Single greenfield JS task; IN/PK skew & 55.8\% faster; +7\,pp (n.s.); 35\% self-est. & Early causal Copilot RCT & $n{=}95$ devs (70 compl.) & Not stated & Multi-week enterprise studies \\
Cui et al. (2026)~\cite{cui2026highskilled} & Firm-specific task-count metrics & +26.08\% completed tasks; junior lift & Pooled 3-firm field RCT & 4,867 corporate devs & Not released & Long-run quality \& promotion \\
Paradis et al. (2025)~\cite{paradis2025enterprise} & Single firm (Google); internal tasks & $\sim$21\% shorter task time & Enterprise AI speed RCT & $n{=}96$ Google devs & Not released & Review \& incident tracking \\
Google DORA (2025)~\cite{dora2025ai} & Self-report survey design & 90\% use; +throughput; $-$stability & Delivery stability \& platform link & $\sim$5,000 tech pros & DORA public report & Causal telemetry panels \\
Handa et al. (2025)~\cite{handa2025anthropic} & Claude users only; U.S. O*NET map & 57\% aug./43\% auto.; $\sim$36\% occ. $\ge$25\% & Anthropic Economic Index baseline & 4M+ Claude chats & Public index data & Longitudinal API migration \\
Massenkoff \& McCrory (2026)~\cite{massenkoff2026anthropic} & Early horizon; Claude share proxy & Below ceiling; slower young hiring & Observed exposure metric & Claude + U.S. labor data & Anthropic report & Non-U.S. exposure panels \\
Chatterji et al. (2025)~\cite{chatterji2025chatgpt} & Consumer chat excludes IDE logs & $\sim$10\% adults; 4.2\% chat coding & OpenAI/Harvard global usage study & ChatGPT sample (2022--25) & NBER WP 34255 & Link chat + IDE coding \\
Becker et al. (2025)~\cite{becker2025metr} & Small pool ($n{=}16$); mature OSS & +19\% slower vs. $-$24\% dev forecast & Wild RCT exposing perception gap & 246 real OSS issues & PRs only (see paper) & Re-test 2026+ agent tools \\
He et al. (2026)~\cite{he2026cursor} & OSS only; SonarQube proxies & +30.26\% comp. warn., +41.64\% comp.; $-$64.5\% vel. & Matched DiD + GMM debt study & GitHub + SonarQube & MSR repl. pkg & Enterprise complexity gates \\
Daniotti et al. (2026)~\cite{daniotti2026diffusion} & Python classifier on public OSS & US 28.6\%, IN 20\%; +3.6\% (+6.2\% sen.) & Global diffusion \& \$23--38B value & 170k devs; 30M+ cmts & GitHub + Drive data & Non-Python \& bug rates \\
Chandar \& Teeselink (2026)~\cite{chandar2026countries} & Observational; uneven posting cover & Lower junior share via senior growth & 41-country AI demand panel & 1.25B ads; 154M recs & Not released & South Asia micro-panels \\
Hosseini \& Lichtinger (2025)~\cite{hosseini2025seniority} & U.S. focus; adoption timing & Slower junior hiring; stripped tasks & Seniority-biased change proof & 65M workers; 280k firms & Not released & 3--5 yr promotion tracking \\
Brynjolfsson et al. (2026)~\cite{brynjolfsson2026canaries} & ADP U.S. sample; macro overlap & $-$19--20\% emp. ages 22--25 & High-freq. payroll tracker & U.S. ADP microdata & Not released & Firm AI spend linkages \\
Meng \& Chen (2026)~\cite{meng2026young} & Sector RI $p{=}0.121$; cycle overlap & $-$0.178 log pts (vs. $-$0.193 2008--09) & Historical flow benchmark & U.S. QWI \& CPS & Replication pkg & Post-2026 panel extension \\
Westby et al. (2026)~\cite{westby2026entry} & Stated ads vs. actual hires & $-$14--15\% junior vs. senior ads & Within-title redesign decomp. & Lightcast U.S. SWE & Not released & Offshore hub comparison \\
Frank et al. (2026b)~\cite{frank2026deteriorated} & U.S. focus; observational & Risk rose early 2022 pre-ChatGPT & Pre-LLM macro timing check & UI claims, LinkedIn, syllabi & arXiv preprint & Non-U.S. grad panels \\
Vale (2023)~\cite{vale2023layoffs} & Phenomenological wave fit & 2022--23 cuts spread in waves & Epidemiological layoff forecast & Tech layoff series & arXiv preprint & Combine rate + AI shocks \\
Marjit \& Das (2023)~\cite{marjit2023layoffs} & Theoretical trade model & Macro squeeze shifts outsourcing & Two-tier worker layoff model & Macro tech context & SSRN paper & Post-2024 empirical test \\
\bottomrule
\end{tabular}%
}
\end{center}

\clearpage
\begin{center}
\vspace{4pt}
\scriptsize
\setlength{\tabcolsep}{3pt}
\captionof{table}{7-Column Synthesis Matrix: Counter-Evidence, AI-Washing, Sri Lanka, Education \& FDE (Matrix Rows 19--36)}
\label{tab:synth2}
\resizebox{\textwidth}{!}{%
\begin{tabular}{@{}>{\raggedright\arraybackslash}p{2.35cm}>{\raggedright\arraybackslash}p{2.1cm}>{\raggedright\arraybackslash}p{2.55cm}>{\raggedright\arraybackslash}p{2.4cm}>{\raggedright\arraybackslash}p{2.15cm}>{\raggedright\arraybackslash}p{2.2cm}>{\raggedright\arraybackslash}p{2.25cm}@{}}
\toprule
\textbf{Paper / Report} & \textbf{Limitations} & \textbf{Key Findings} & \textbf{Core Contributions} & \textbf{Datasets} & \textbf{Code / Artifacts} & \textbf{Future Gaps} \\
\midrule
Layoffs.fyi / Challenger (2025)~\cite{layoffsfyi2025} & Self-reported cut reasons & 165k/266k/154k/123k; 54.8k AI (2025) & Annual layoff \& AI-cut tracking & Public layoff notices & Public trackers & Verify actual AI replacement \\
Forrester (2026)~\cite{forrester2026aiwashing} & Forecast model assumptions & 6\% U.S. loss; AI-washing \& rehiring & AI-washing corporate audit & U.S. employer forecast & Forrester report & Track quiet rehires 2027+ \\
Chiu / Revealera \& Indeed (2026)~\cite{chiu2025fde} & Small base exaggerates \% growth & FDE +1,165\% (2025); +729\% YoY (2026) & FDE surge \& industry breakdown & $\sim$1k FDE ads + Indeed & Public articles & Track retention \& SL demand \\
Humlum \& Vestergaard (2025)~\cite{humlum2025still} & 2-yr window; Nordic buffers & Null $>$2\% earnings/hours effects & Survey linked to tax registers & Danish admin registers & Not released & Lagged agentic-era effects \\
Kauhanen \& Rouvinen (2025)~\cite{kauhanen2025finland} & Short horizon; rigid market & No sig. agg. emp. or wage change & National synthetic DiD & Finnish admin data & Not released & Junior CS subgroup splits \\
Facius \& Iacono (2026)~\cite{facius2026norway} & Early horizon; high-welfare state & No robust young-worker loss & Norwegian register quasi-exp. & Norway 2015--2025 & Not released & Cross-country moderators \\
Lambert \& Schindler (2026)~\cite{lambert2026broken} & AI vs. WFH collinearity & WFH absorbs junior AI drop & Key confounder check & 4-country panel & Not released & Separate WFH vs. LLM shocks \\
Frank et al. (2026a)~\cite{frank2026exposed} & Methodological synthesis & Exposure $\neq$ wage/job forecast & Guardrail vs. hype metrics & Exposure frameworks & Not released & Dynamic task elasticity \\
Maier et al. (2026)~\cite{maier2026meta} & Small subgroup cells & $g{=}0.33$ (0.73 lab; 0.19 ent., 0.01 OSS); $g{=}{-}0.06$ AI-off exam & Meta-analysis: speed vs. learn & 23 studies, 27 effects & GitHub repo + PRISMA & Classroom-to-job transfer \\
Demirci et al. (2025)~\cite{demirci2025freelance} & Gig market $\neq$ salaried jobs & $-$21\% writing/coding; higher pay & Online labor platform DiD & Freelancing postings & Not released & Displaced worker transitions \\
World Bank (2025)~\cite{worldbank2025jobs} & Macro posting proxies & SL 7.3\% AI ads (\#1 SA); lowest compl. & South Asia AI exposure report & Regional ads \& LFS & World Bank data & SL firm-level causal data \\
Kaluarachchi \& Jayathilaka (2024)~\cite{kaluarachchi2024brain} & Pre-ChatGPT end (2022) & 311,056 dep.; $-$7.8\% GDP; VECM 9.232; Granger $p{=}0.0017$ & Econometric brain-drain study & SLBFE, CBSL, LFSDCS, UGC (1986--22) & PLOS ONE S1--S10 files & Extend 2023--2026 panel \\
Kandewatta \& Rajkumar (2026)~\cite{kandewatta2026exports} & No role-level breakdown & IT/ITES exports buffer BOP crisis & Monthly ARDL resilience study & SL exports (2010--25) & Not released & Pricing vs. volume split \\
Weerasinghe et al. (2026)~\cite{weerasinghe2026llm} & Single SL univ. (UCSC, $N{=}157$) & 56.1\% daily; 94.9\% assess; 54.8\% verify & Seniority \& verify SE study & Survey (157) + 20 purposive participants & Online instruments/tasks & Multi-firm longitudinal debt \\
Ranatunga et al. (2025)~\cite{ranatunga2025cognitive} & Self-report survey ($n{=}177$) & Speed up; overreliance risks crit. think. & SL IT cognitive-skill evidence & $N{=}177$ SL IT survey & Not released & Objective skill-atrophy tests \\
Martin-Lopez et al. (2026)~\cite{martinlopez2026understanding} & Short-horizon lab ($n{=}69$) & Higher completeness; $-$12.5\% ownership & Comprehension debt metrics & Telemetry \& quizzes & Repl. package & Incident-response impact \\
Robbes et al. (2026)~\cite{robbes2026agentic} & Public GitHub heuristics & 22.2--28.7\% agents; 31 vs. 11 lines & Coding-agent OSS baseline & GitHub agent commits & GitHub code + Zenodo data & Agent PR defect rates \\
Amarasooriya (2024)~\cite{amarasooriya2024ict} & Pre-2025 agentic surge & Cloud \#1 SL demand; degree gaps & ACM/IEEE-to-SL mapping & SL ICT surveys & Not released & Add LLMOps, evals \& sec. \\
\bottomrule
\end{tabular}%
}
\end{center}

\end{document}